\documentclass[10pt,logo,copyright]{nvidiatechreport}
\renewcommand{\today}{December 2026}

\usepackage[numbers,sort]{natbib}

\usepackage{amsmath,amsfonts,bm}

\def\eqref#1{equation~\ref{#1}}

\def\1{\bm{1}}

\DeclareMathAlphabet{\mathsfit}{\encodingdefault}{\sfdefault}{m}{sl}
\SetMathAlphabet{\mathsfit}{bold}{\encodingdefault}{\sfdefault}{bx}{n}

\usepackage{amsmath}
\usepackage{amssymb}
\usepackage{booktabs}
\usepackage{graphicx}
\usepackage{etoc}
\usepackage{multirow}
\usepackage{placeins}
\usepackage{float}
\usepackage{wrapfig}
\makeatletter
\def\fps@figure{tbp}
\def\fps@table{tbp}
\makeatother

\titleformat{\paragraph}[runin]
  {\normalfont\normalsize\bfseries}{\theparagraph}{1em}{#1}
\titlespacing*{\paragraph}{0pt}{2ex plus2pt minus1pt}{0.6em}
\hypersetup{
  colorlinks=true,
  allcolors=nvidiagreen,
  pdftitle={Rover: Interaction-Preserving Video Reshooting},
  pdfauthor={Chaoyue Song, Tianshi Cao, Kangxue Yin, Shengyu Huang, Tianchang Shen, Zan Gojcic, Fayao Liu, Guosheng Lin, Jiawei Ren}
}

\newcommand{\method}{Rover}
\definecolor{tablebestgreen}{HTML}{76B900}
\definecolor{tablesecondgreen}{HTML}{DCF1B6}
\newcommand{\tablebest}[1]{\cellcolor{tablebestgreen}\textbf{#1}}
\newcommand{\tablesecond}[1]{\cellcolor{tablesecondgreen}#1}
\DeclareRobustCommand{\tableranklegend}{\begingroup\setlength{\fboxsep}{1pt}\colorbox{tablebestgreen}{\color{black}best} / \colorbox{tablesecondgreen}{\color{black}second-best}\endgroup}
\newcolumntype{Z}{>{\columncolor{white}[\tabcolsep][0pt]}c}
\newcommand{\inlinetablebest}[1]{\begingroup\setlength{\fboxsep}{0pt}\colorbox{tablebestgreen}{\kern0.7pt\strut\textbf{#1}\kern0.7pt}\endgroup}
\newcommand{\inlinetablesecond}[1]{\begingroup\setlength{\fboxsep}{0pt}\colorbox{tablesecondgreen}{\kern0.7pt\strut#1\kern0.7pt}\endgroup}

\newcommand{\projecturl}{https://research.nvidia.com/labs/sil/projects/rover/}

\title{\method{}: Interaction-Preserving Video Reshooting}

\DeclareRobustCommand{\roveraffilmark}[1]{\raisebox{0.65ex}{\normalfont\fontsize{6}{7}\selectfont #1}}
\makeatletter
\renewcommand{\AB@authnote}[1]{\protect\roveraffilmark{#1}}
\renewcommand{\AB@affilnote}[1]{\protect\roveraffilmark{#1}}
\makeatother

\author[1,2]{Chaoyue Song}
\author[1]{Tianshi Cao}
\author[1]{Kangxue Yin}
\author[1]{Shengyu Huang}
\author[1]{Tianchang Shen}
\author[1]{Zan Gojcic}
\author[3]{Fayao Liu}
\author[2]{Guosheng Lin}
\author[1,*]{Jiawei Ren}
\affil[1]{NVIDIA}
\affil[2]{Nanyang Technological University}
\affil[3]{A*STAR}
\correspondingauthor{}
\newcommand{\rovertitlenotes}{\par\nobreak
  \begingroup
    \setlength{\parskip}{0pt}\normalfont\fontsize{8}{11}\selectfont
    \noindent\roveraffilmark{*}Corresponding author\par\nobreak
    \noindent{\fontsize{9}{11}\selectfont
      \href{\projecturl}{\texttt{\projecturl}}}\par
  \endgroup}
\makeatletter
\@namedef{@sep6}{\protect\\}
\g@addto@macro\@author{\rovertitlenotes}
\makeatother

\begin{document}
\etocdepthtag.toc{main}

\maketitle

\begin{abstract}
Extending video reshooting from general scenes to object interactions
requires preserving contact, motion, and object state across viewpoints.
However, existing synchronized multi-view datasets offer limited
coverage of interaction dynamics under diverse camera trajectories.
We present \textbf{\method{}} for interaction-preserving video
reshooting. Our approach distills interaction and dynamics priors from a
pretrained video generator through \textbf{ObjAlive},
a collection of 13.5K filtered videos produced via image-to-video
generation. The collection covers contact-rich manipulation, fluid motion,
deformation, topology changes, articulation, and appearance changes.
We combine it with synchronized multi-view and real single-view
videos to fine-tune a video diffusion model conditioned on source videos and target-view warps.
Blinded four-way human evaluation favors \method{},
which receives 71.6\% and 63.6\% of interaction-fidelity votes on held-out
human--object interaction and robotic manipulation videos, respectively.
Among the compared methods, \method{} also achieves the best
source--output consistency (MEt3R) in both domains and the best
hand-pose consistency (PA-MPJPE) on human--object videos.
These results indicate generalization to robotic manipulation
without robot-specific fine-tuning.
A controlled, step-matched ablation demonstrates the benefit of
ObjAlive for preserving contact and non-rigid dynamics.

\end{abstract}
{\abscontent\par}

\noindent\begin{minipage}{\textwidth}
  \centering
  \setlength{\abovecaptionskip}{3pt}
  \includegraphics[width=\linewidth]{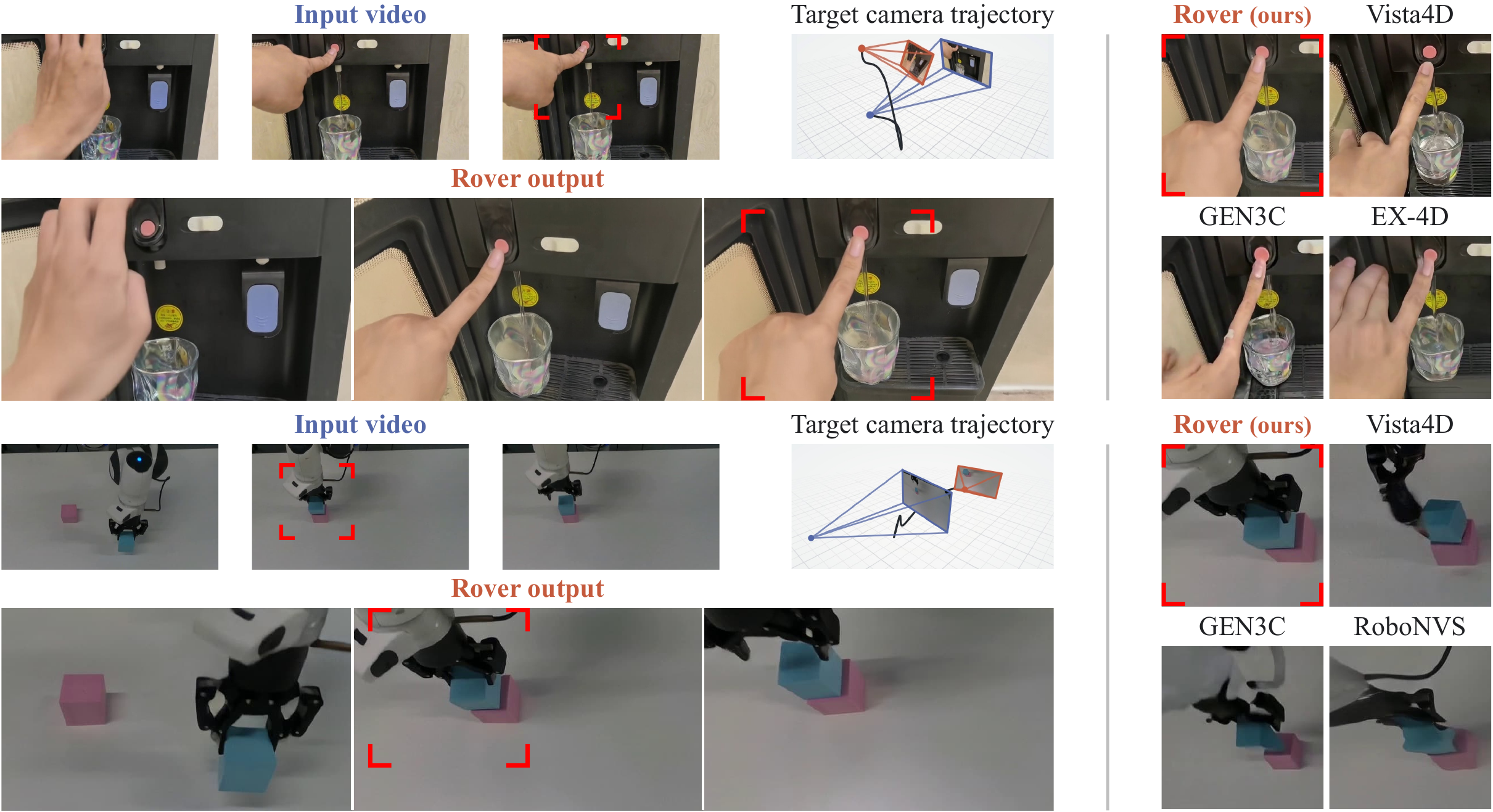}
  \captionof{figure}{\textbf{Interaction-preserving video reshooting with \method{}.}
Given an input video and a target camera trajectory, \method{}
synthesizes novel views while preserving human--object and
robot--object interactions. Blue and orange denote source and target cameras, respectively.}
  \label{fig:teaser}
\end{minipage}
\par

\section{Introduction}
\label{sec:introduction}

\begin{wrapfigure}{R}{0.50\textwidth}
  
  \centering
  \setlength{\abovecaptionskip}{2pt}
  \includegraphics[width=\linewidth]{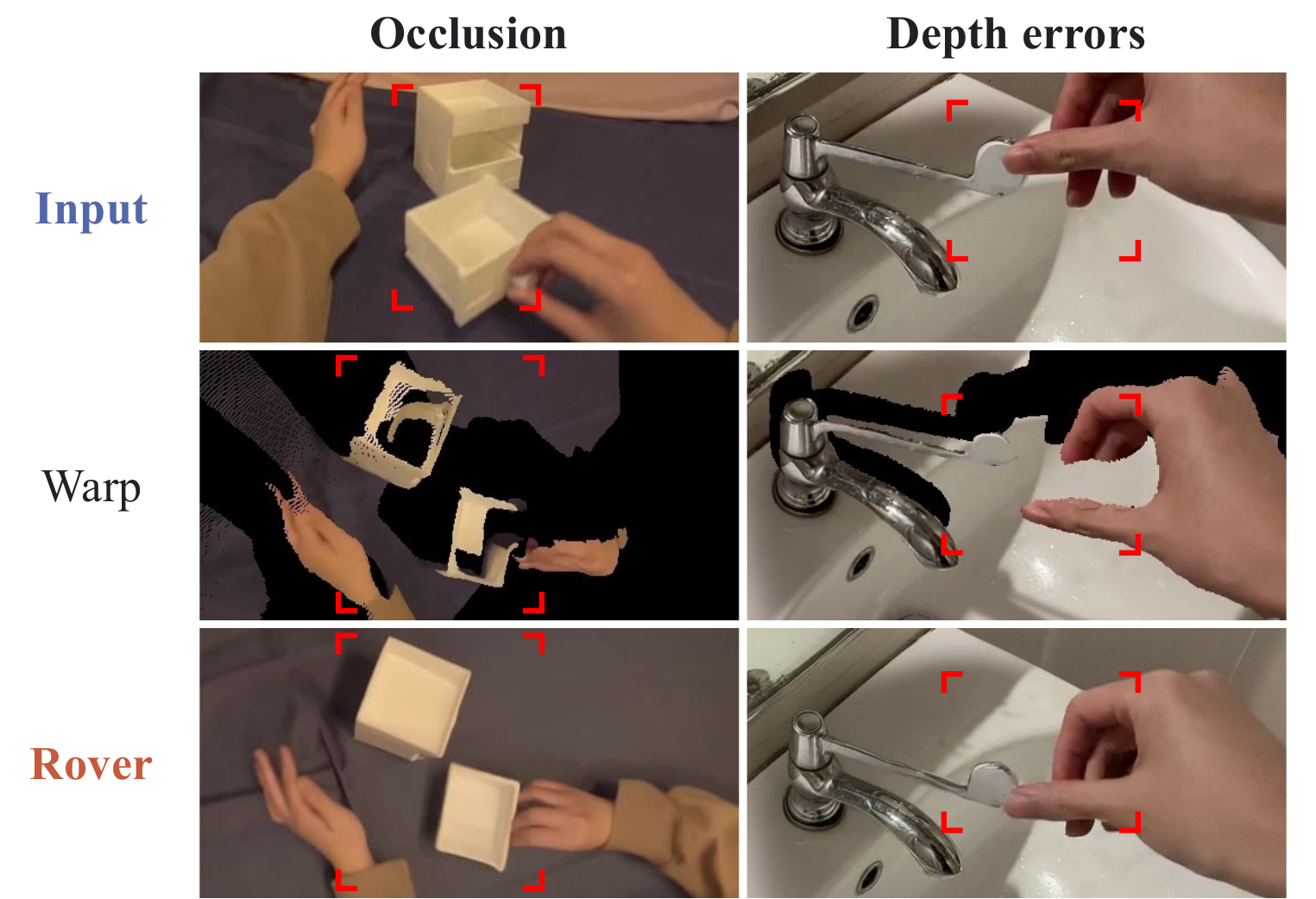}
  \caption{\method{} fills missing regions and restores finger--handle contact.}
  \label{fig:intro-motivation}
  
\end{wrapfigure}

Generative video models open a path to embodied simulation, from
creating 3D environments~\citep{shen2026lyra} to synthesizing observations for
closed-loop driving~\citep{nvidia2026omnidreams}. Extending these capabilities
toward manipulation requires consistent contact, deformation, and event timing
across viewpoints. We study \emph{interaction-preserving video reshooting}: given a source video and a user-specified camera trajectory, synthesize new views that preserve the observed interaction (Figure~\ref{fig:teaser}).

Despite progress on general dynamic
scenes~\citep{bai2025recammaster,yu2025trajectorycrafter,ren2025gen3c,lin2026vista4d},
fine-grained interactions remain challenging. Hands, tools, and robot
arms occlude objects and contact regions that become visible from new
viewpoints. Plausible outputs can still misrepresent hand geometry,
contact relationships, or object-state changes. In geometry-guided
methods, inaccurate depth further distorts thin structures and contact
regions, requiring the model to correct projections while synthesizing newly
visible content (Figure~\ref{fig:intro-motivation}).

Synchronized multi-view videos, captured in real environments or
rendered in simulation~\citep{chao2021dexycb,wang2026ho,bai2025recammaster,jiang2026syn4d,zhou2026physinone},
provide direct cross-view supervision. However, general
dynamic-scene datasets offer varied camera motion but few
contact-rich events, while specialized interaction datasets often use
fixed cameras and cover limited objects and actions.
Real single-view videos~\citep{liu2022hoi4d} add diversity,
but covering specific object--event combinations still requires
finding or recording suitable examples.

Our key finding is that \emph{interaction and dynamics priors
learned by a pretrained video generator can improve reshooting
through generated training videos}.
We distill these priors by training a reshooting model to
reconstruct generated clips from incomplete geometric observations,
using pseudo-view pairs constructed through double
reprojection~\citep{yu2025trajectorycrafter}.
The generator supplies plausible events, while the reshooting
model learns to preserve them under viewpoint changes.

We instantiate this strategy with \textbf{ObjAlive}, a collection
of 13.5K filtered I2V-generated videos. Starting from object-centric
images~\citep{han2024mvimgnet2,reizenstein2021common,liu2025uncommon},
we generate videos with event-specific prompts using a pretrained
I2V model~\citep{wan2025wan}, filtering out implausible dynamics
and visual artifacts. The collection covers contact-rich
manipulation, articulation, non-rigid deformation, topology changes,
fluid motion, and appearance changes associated with object-state
transitions. These clips provide training examples without requiring synchronized
multi-view capture. Camera trajectories can be sampled independently
of the generated events. We combine these generated videos with synchronized
multi-view and supplementary real single-view videos, retaining
direct cross-view supervision while broadening interaction coverage.

Using this training mixture, we develop \textbf{\method{}} for
interaction-preserving video reshooting by fine-tuning a pretrained
video diffusion model~\citep{wan2025wan}.
We retain the unwarped source as a separate condition to anchor
appearance and interaction dynamics, while target-view warps
provide spatially aligned but incomplete observations.
Camera rays specify viewpoints independently of warp visibility,
while timestamp-aligned coordinate maps associate warped
observations with source pixels.
We inject these encodings before query and key projections
to guide attention between source and target tokens.
We further extend reshooting to long videos through history
conditioning and static background memory.

Blinded four-way human evaluation favors \method{}
in interaction fidelity, visual quality, and camera control, with 71.6\%
and 63.6\% of interaction-fidelity votes on held-out human--object and
robotic manipulation videos, respectively
(Table~\ref{tab:hoi-robotics-user-study}).
These results indicate generalization to robotic manipulation
without robot-specific fine-tuning.
In a controlled, step-matched ablation, 69.0\% of interaction-fidelity
judgments favor the model trained with ObjAlive. Qualitative
comparisons show better preservation of contact and non-rigid dynamics
(Figure~\ref{fig:sv-comparison} and
Appendix~\ref{sec:appendix-objalive-ablation}).

Our contributions are:
(i) we distill a pretrained video generator's interaction and
dynamics priors into reshooting through generated single-view videos;
(ii) we construct ObjAlive, 13.5K filtered I2V-generated
videos that broaden interaction and dynamics coverage without
additional synchronized capture; and
(iii) we develop \method{} for interaction-preserving reshooting,
including long videos, and demonstrate its generalization to
robotic interactions without robot-specific fine-tuning.

\section{Related Work}
\label{sec:related-work}

\paragraph{Camera-controlled video generation and reshooting.}
Camera-controlled video generation spans
text-to-video~\citep{wang2024motionctrl,he2024cameractrl,bahmani2025vd3d,yang2024direct,bahmani2025ac3d,kuang2024collaborative,bai2025syncammaster} and image-to-video~\citep{xu2024camco,zheng2024cami2v,li2025realcam,feng2025i2vcontrol,watson2025controlling,he2025cameractrl}. Video reshooting additionally conditions on a source sequence to preserve its appearance and dynamics under a new camera trajectory.
Approaches without explicit scene reconstruction learn view transformations
using camera embeddings~\citep{van2024generative,bai2025recammaster,fu2026plenoptic,li2026cameraanything}
or camera motion from reference videos~\citep{luo2025camclonemaster}. Geometry-conditioned methods instead render reconstructed scene geometry into target view~\citep{yu2025trajectorycrafter,hu2025ex,ren2025gen3c,lin2026vista4d,chen2025cognvs,cao2026freeorbit4d,zhu2026world}. Other methods explore trajectory-based
attention~\citep{xiao2025trajectory},
masked per-video fine-tuning~\citep{jeong2025reangle,zhang2025recapture},
or training-free sampling guided by warped
observations~\citep{you2024nvs}. Our model combines target-view warps, Pl\"{u}cker camera embeddings~\citep{sitzmann2021light}, and
coordinate-based source--target correspondences. Building on these conditioning mechanisms, we focus on
interaction-preserving supervision, complementing synchronized
multi-view and real single-view videos with I2V-generated examples
to broaden interaction and dynamics coverage.

\paragraph{Novel-view synthesis for human and robotic interactions.}
Novel-view synthesis of human--object interactions has been explored
through neural reconstruction~\citep{liu2023hosnerf,qu2023novel,
choi2024handnerf} and Gaussian
representations~\citep{on2025bigs,zhang2025egogaussian}. In robotics, view synthesis and controllable video generation support
demonstration augmentation and manipulation policy
learning~\citep{tian2024view,cai2026beyond,gu2026vistabot,chen2026anyworld},
while multi-view video generation provides synchronized views of
robotic manipulation~\citep{fu2026plenoptic}.  Related work targets human egocentric video generation from
exocentric observations~\citep{luo2024put,kang2026egox},
or robot wrist-view generation from external
views~\citep{qian2025wristworld}. We study object-centric camera control
across human and robotic interactions, preserving action timing,
contact, and object state. We complement synchronized captures such as
DexYCB~\citep{chao2021dexycb} and HO-Cap~\citep{wang2026ho} with
generated examples to expand interaction coverage without requiring
additional synchronized captures for every event.

\section{Method}
\label{sec:method}

\subsection{Problem Setup and Overview}
\label{sec:method-formulation}

Given a source video
$\mathbf{V}^{\mathrm{src}}=\{V_t^{\mathrm{src}}\}_{t=0}^{N-1}$
and a target camera trajectory
$\mathbf{C}^{\mathrm{tgt}}=\{C_t^{\mathrm{tgt}}\}_{t=0}^{N-1}$,
we synthesize a target-view video
$\mathbf{V}^{\mathrm{tgt}}=\{V_t^{\mathrm{tgt}}\}_{t=0}^{N-1}$
while preserving the observed contact, motion, deformation,
and object-state transitions at matched timestamps.

Our key idea is to distill interaction and dynamics priors from a
pretrained video generator into a camera-controlled video reshooting
model through reconstruction. ObjAlive supplies generated
single-view videos, and \method{} learns to reconstruct the original
clips from incomplete geometric observations produced by virtual-view
reprojection. We complement this reconstruction training with real
single-view videos and direct cross-view supervision from synchronized
multi-view recordings.

\subsection{ObjAlive: Interactions and Object Dynamics}
\label{sec:objalive}

To broaden the interactions and object dynamics available for
training, we construct ObjAlive, a collection of 13.5K
filtered videos produced through image-to-video generation.
Starting from object-centric images, we specify events involving
contact, articulated motion, deformation, and changes in object
state to generate examples for interaction-preserving reshooting.

\begin{figure*}[tbp]
  \centering
\includegraphics[width=\textwidth,trim=0bp 0bp 268bp 34bp,clip]
    {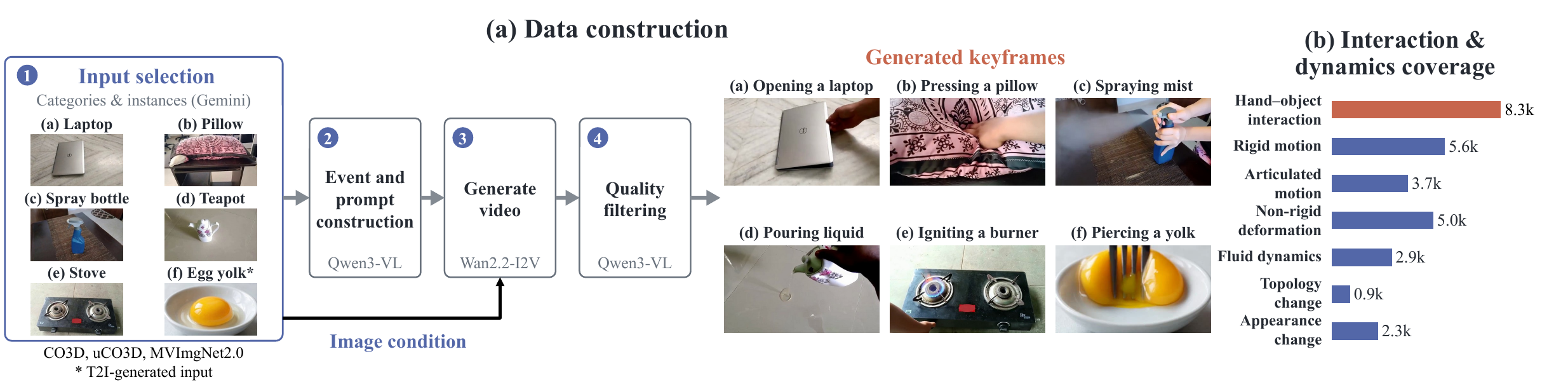}
  \caption{\textbf{Construction of ObjAlive.}
Selected object images and event prompts guide I2V generation,
followed by quality filtering to obtain 13.5K videos.
Representative keyframes illustrate the resulting object interactions
and diverse dynamics.}
  \label{fig:i2v_data_construction}
\end{figure*}

\paragraph{Selection and generation.}
We begin with real images from object-centric multi-view
collections, including
MVImgNet2.0~\citep{yu2023mvimgnet,han2024mvimgnet2},
CO3D~\citep{reizenstein2021common}, and
uCO3D~\citep{liu2025uncommon}.
Gemini~\citep{team2023gemini} identifies object categories
whose instances can exhibit meaningful dynamics, and we sample
instances from each selected category.
For each instance, we select the image that maximizes
mask-based object visibility.
We additionally generate object-centric images using
Qwen-Image-2512~\citep{wu2025qwen} to further diversify the inputs.
For each input image,
Qwen3-VL-30B-A3B-Instruct~\citep{bai2025qwen3}
proposes a plausible dynamic event and refines its description
into a detailed I2V prompt.
Wan2.2-I2V-A14B~\citep{wan2025wan} then generates a video
conditioned on both the image and prompt.
Figure~\ref{fig:i2v_data_construction} summarizes the pipeline.

\paragraph{Filtering.}
We first remove clips with insufficient dynamics using motion-vector
statistics and frame differences. We then use Qwen3-VL to discard
clips with implausible dynamics or obvious visual artifacts, while
preserving plausible changes in shape, appearance, and physical state.
We additionally perform manual review to identify errors missed
by the automated filtering.
These steps help reduce generation errors in the training supervision.

\par
\noindent\begin{minipage}[t]{\dimexpr0.65\textwidth-\columnsep\relax}
\vspace{0pt}
\paragraph{Coverage.}
Figure~\ref{fig:objalive-coverage} summarizes seven interaction
and dynamics categories in ObjAlive. Categories are non-exclusive; a video may exhibit multiple
types of interaction and dynamics.
Alongside hand--object interaction and rigid motion, the collection
covers non-rigid deformation, articulated motion, fluid dynamics,
appearance changes, and topology changes.
These videos include both contact-rich human--object manipulation
and object dynamics without human involvement.
ObjAlive contains no robotic manipulation videos.
For training, we construct pseudo-view pairs under sampled
interaction-centric camera trajectories, independently of the
generated events, as described in Section~\ref{sec:method-training}.

\end{minipage}\hfill
\begin{minipage}[t]{0.35\textwidth}
  \vspace{0pt}
  \centering
  \includegraphics[width=0.84\linewidth,trim=916bp 20bp 20bp 66bp,clip]
  {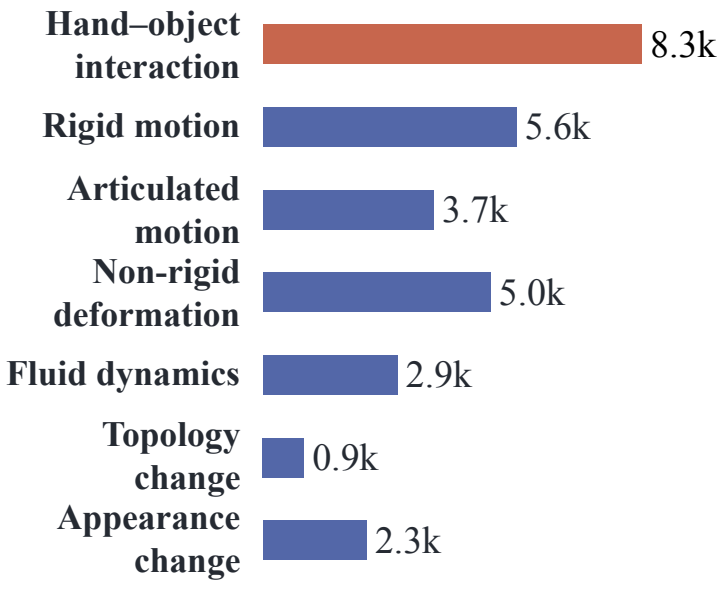}
  \captionof{figure}{\textbf{ObjAlive coverage.}}
  \label{fig:objalive-coverage}
\end{minipage}\par

\subsection{\method{}: Interaction-Preserving Video Reshooting}
\label{sec:method-rover}

\begin{figure}[htbp]
  \centering
  \includegraphics[width=\linewidth]{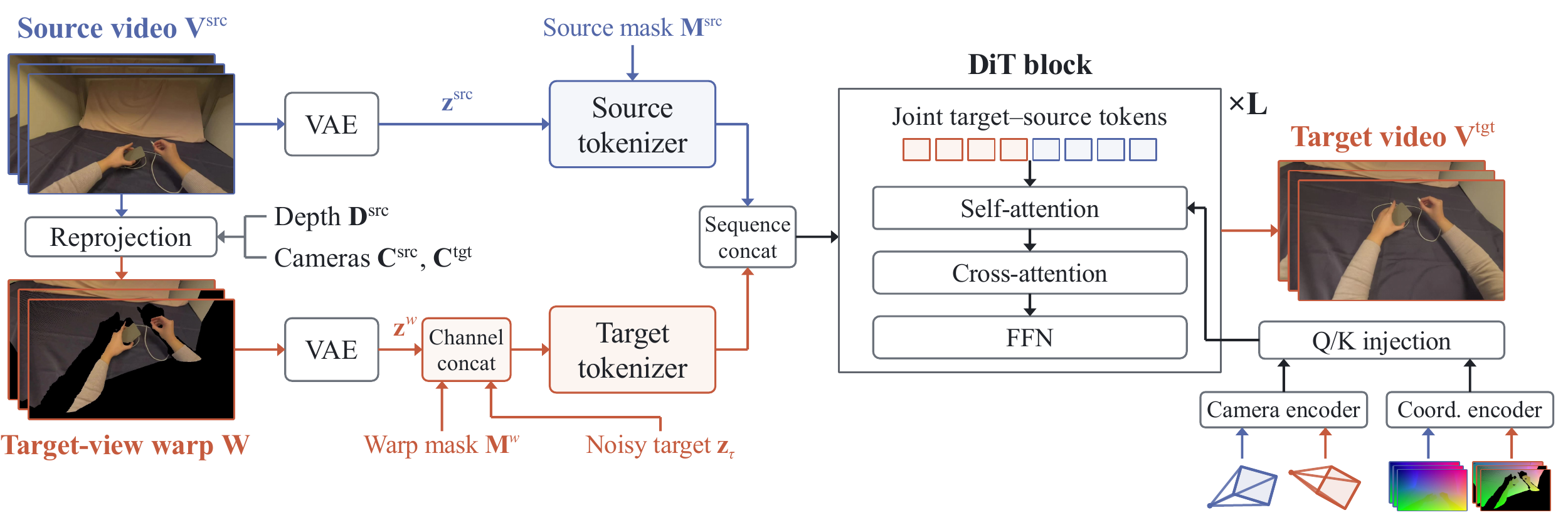}
  \caption{\textbf{Overview of \method{}.}
We reproject the source video using depth and cameras to
obtain a target-view warp. The noisy target latent, warp latent,
and warp-conditioning mask are concatenated along the channel
dimension and tokenized, then processed jointly with source tokens.
In each DiT block, camera and coordinate encoders embed source/target
Pl\"ucker rays and source/warped coordinate maps into the query/key
inputs of self-attention, guiding source--target matching.}
  \label{fig:method-overview}
  
\end{figure}

\method{} uses target-view warps for spatially aligned guidance
and retains the unwarped source as a separate condition to anchor
appearance and interaction dynamics when reprojections are
incomplete or distorted.
Camera and coordinate encodings guide matching between source
and target tokens (Figure~\ref{fig:method-overview}).
We first describe the conditioning inputs and model architecture,
then present reconstruction-based training and the extension
to long-video generation.

\subsubsection{Conditioning and Architecture}
\label{sec:method-conditioning}
\label{sec:method-architecture}

\paragraph{Source and warp conditions.}
We denote source and target cameras by $C_t^a=(K_t^a,P_t^a)$,
where $a\in\{\mathrm{src},\mathrm{tgt}\}$, $K_t^a$ contains
the intrinsics, and $P_t^a$ is the camera-to-world transformation.
Source depths $\mathbf{D}^{\mathrm{src}}$ and source camera
parameters are obtained from dataset annotations when available,
or estimated using DA3~\citep{lin2025depth}.
Depth-aware forward reprojection
$\mathcal{R}$~\citep{ren2025gen3c,yu2025trajectorycrafter}
maps source observations to the target cameras at matched timestamps:
\begin{equation}
\mathbf{W}
=
\mathcal{R}\!\left(
\mathbf{V}^{\mathrm{src}},\mathbf{D}^{\mathrm{src}},
\mathbf{C}^{\mathrm{src}},\mathbf{C}^{\mathrm{tgt}}
\right).
\label{eq:method-reprojection}
\end{equation}
The warp $\mathbf{W}$ provides spatially aligned appearance.
Its conditioning mask $\mathbf{M}^w$ is all ones when the warp
condition is retained and all zeros when it is dropped.
Since observed warp pixels can also contain depth-induced
distortions, we retain the original source video as a separate
condition providing appearance and interaction dynamics.

\paragraph{Camera and coordinate encodings.}
We encode source and target cameras using per-pixel
Pl\"ucker rays~\citep{he2024cameractrl, sitzmann2021light}, providing viewpoint
information independently of warp visibility. All cameras are expressed relative to the first target camera,
$\widetilde{P}_t^a=(P_0^{\mathrm{tgt}})^{-1}P_t^a$.

To complement these viewpoint cues with pixel correspondences,
we adapt coordinate-based conditioning to dynamic video view
synthesis. Rather than deriving coordinate conditions from a
single image~\citep{seo2024genwarp} or retrieved history
frames~\citep{shen2026lyra}, we construct source and warped
coordinate maps at matched timestamps throughout the input video.
Each source pixel receives the descriptor
$\mathbf{c}_t^{\mathrm{src}}(u,v)
=(\bar{u},\bar{v},\bar{D}_t^{\mathrm{src}}(u,v))$,
where image coordinates are normalized to $[-1,1]$ and depth
is min--max normalized over the source clip.
We reproject source UV maps alongside RGB to obtain warped
coordinates, then combine them with depth in the target camera
coordinate system to form $\mathbf{c}^{\mathrm{tgt}}$.
For attention conditioning, we sample one six-dimensional
Pl\"ucker ray per DiT token and pack coordinate maps onto
the same token grid.

\paragraph{Joint processing and attention.}
We initialize from Wan2.1-I2V-14B~\citep{wan2025wan} and encode
the source, warp, and target videos with its frozen VAE
$\mathcal{E}$.
We add diffusion noise to the target latent, while source
and warp latents remain clean when their conditions are retained.
The noisy target latent, warp latent, and warp-conditioning mask
are concatenated along the channel dimension and projected
into target tokens.
Source latents are tokenized separately, with a learned mask
embedding~\citep{lin2026vista4d} indicating missing or dropped
source observations.
We concatenate target and source tokens into a single
sequence~\citep{bai2025recammaster} and process them jointly
through the DiT~\citep{peebles2023scalable}, predicting only
the target segment.

In each self-attention block, we separately encode Pl\"ucker
rays and coordinate maps and sum their embeddings to obtain
$\mathbf{e}_i$ for token $i$.
We add $\mathbf{e}_i$ to the attention-input feature $\mathbf{h}_i$
before the query and key projections, leaving the value
projection unchanged~\citep{shen2026lyra}:
\begin{equation}
\widehat{\mathbf{q}}_i=W_Q(\mathbf{h}_i+\mathbf{e}_i),\qquad
\widehat{\mathbf{k}}_i=W_K(\mathbf{h}_i+\mathbf{e}_i),\qquad
\mathbf{v}_i=W_V\mathbf{h}_i.
\label{eq:method-geometry-attention}
\end{equation}
This allows camera geometry and pixel correspondences to guide
attention between source and target tokens. The ray projections and final layers of the coordinate encoders
are zero-initialized, so the added embeddings do not affect
attention at initialization.

\subsubsection{Distilling Interaction Priors via Reconstruction}
\label{sec:method-training}

\paragraph{Single-view reconstruction.}
For a clip $\mathbf{V}$ from ObjAlive with cameras
$\mathbf{C}$, we sample a virtual interaction-centric trajectory
$\mathbf{C}^{\mathrm{virt}}$ and apply double
reprojection~\citep{yu2025trajectorycrafter}:
\begin{equation}
\mathbf{V}
\xrightarrow{\mathbf{C}^{\mathrm{virt}}}
\widetilde{\mathbf{V}}^{\mathrm{src}}
\xrightarrow{\mathbf{C}}
\widetilde{\mathbf{W}}.
\label{eq:method-double-reprojection}
\end{equation}
The model reconstructs $\mathbf{V}$ from the pseudo-source
$\widetilde{\mathbf{V}}^{\mathrm{src}}$ and its target-view warp
$\widetilde{\mathbf{W}}$.
The first reprojection provides the source-validity mask;
the warp-conditioning mask follows the definition above.
Reconstructing generated clips from incomplete observations
distills the generator's interaction and dynamics priors into
the reshooting model.
The same procedure applies to real single-view clips~\citep{liu2022hoi4d}.

\paragraph{Complementary multi-view supervision.}
For synchronized multi-view videos, we select source and target
clips from different cameras over the same temporal window.
The source clip provides the conditioning inputs, while the
synchronized target clip supplies direct cross-view supervision.
Combining these pairs with single-view reconstruction broadens
the coverage of interactions and dynamics while retaining
supervision from observed target views.
Table~\ref{tab:training_video_data} summarizes the training mixture.

\paragraph{Training objective.}
We optimize both types of training pairs using flow
matching~\citep{lipman2022flow}.
Given the target latent
$\mathbf{z}_0=\mathcal{E}(\mathbf{V}^{\mathrm{tgt}})$
and Gaussian noise
$\boldsymbol{\epsilon}\sim\mathcal{N}(\mathbf{0},\mathbf{I})$,
we construct the noisy latent
$\mathbf{z}_\tau=(1-\tau)\mathbf{z}_0+\tau\boldsymbol{\epsilon}$
at timestep $\tau\in[0,1]$ and minimize
\begin{equation}
\mathcal{L}_{\mathrm{FM}}
=
\mathbb{E}_{(\mathbf{z}_0,\mathcal{C}),\,\tau,\,\boldsymbol{\epsilon}}
\!\left[
\left\|
v_\theta(\mathbf{z}_\tau,\tau;\mathcal{C})
-(\boldsymbol{\epsilon}-\mathbf{z}_0)
\right\|_2^2
\right],
\label{eq:method-flow-matching}
\end{equation}
where $v_\theta$ denotes the DiT model and $\mathcal{C}$ collects
the source video, warp, source-validity and warp-conditioning
masks, together with camera and coordinate encodings.
The target video is the original clip for single-view reconstruction
and the synchronized target view for multi-view training.

\subsubsection{Long-Video Generation}
\label{sec:method-long-video}

We extend generation to long videos through overlapping windows
and 3D background memory.
We fine-tune a history-conditioned model that generates the
first window without history and subsequent windows conditioned
on overlapping frames from the preceding output.
To reuse content beyond the overlap, we reconstruct static
background from generated views and accumulate it in a shared
3D memory, excluding dynamic objects.
We render this memory at subsequent target viewpoints to fill
missing regions in the source-to-target warp while preserving
valid source observations.
Appendix~\ref{sec:appendix-long-video} details
history-conditioned training, the window schedule, and memory
construction.

\section{Experiments}
\label{sec:experiments}
\subsection{Experimental Setup}
\label{sec:exp-setup}

\paragraph{Implementation details.}
We fine-tune the self-attention layers and conditioning modules
of Wan2.1-I2V-14B~\citep{wan2025wan}, while freezing the video VAE,
cross-attention layers, and feed-forward layers.
The final model generates 49-frame videos at a resolution of
$832\times480$. During training, source and warp conditions
are independently dropped with probability $0.1$.
At inference, we use 50 sampling steps and empty text prompts.
Appendix~\ref{sec:appendix-implementation} provides further details.

\paragraph{Training data.}
\label{sec:method-v2-data}
Our training mixture combines synchronized multi-view videos
with generated and real single-view videos.
MultiCamVideo~\citep{bai2025recammaster},
Syn4D~\citep{jiang2026syn4d}, and
PhysInOne~\citep{zhou2026physinone} provide synthetic dynamic
scenes with varied camera configurations, while
DexYCB~\citep{chao2021dexycb} and HO-Cap~\citep{wang2026ho}
provide real hand--object interactions.
The single-view data combine ObjAlive with
2.9K real interaction clips from HOI4D~\citep{liu2022hoi4d}.
For ObjAlive, we generate about 15K clips, and 13.5K (90\%) pass all filters.
Table~\ref{tab:training_video_data} summarizes the processed
scenes or sequences used for training and their geometry sources.
Depth and camera preparation are detailed in
Appendix~\ref{sec:appendix-data}.

\begin{table*}[htbp]
  \centering
  \scriptsize
  \setlength{\tabcolsep}{4pt}
  \caption{\textbf{Video data used for training.} Multi-view videos
  provide direct cross-view supervision; single-view videos provide
  double-reprojection reconstruction tasks. Counts report processed
  scenes or sequences used for training, rather than full dataset sizes.}
  \label{tab:training_video_data}
  \begin{tabular}{@{}llrcll@{}}
    \toprule
    Dataset & Domain & \multicolumn{1}{c}{Count} & Views &
    Camera setup & Depth and camera source \\
    \midrule
    \multicolumn{6}{@{}l}{\textit{Multi-view videos}} \\
    MultiCamVideo & Synthetic general scenes & 13.6K & 8--9 &
    Moving & Predicted depth and cameras \\
    Syn4D & Synthetic dynamic scenes & 565 & 8 &
    Static and moving & Rendered depth, GT cameras \\
    PhysInOne & Synthetic physical interactions & 5.3K & 13 &
    12 static + 1 moving & Rendered depth, GT cameras \\
    DexYCB & Real hand--object interactions & 1K & 8 &
    Static & Sensor depth, calibrated cameras \\
    HO-Cap & Real hand--object interactions & 64 & 8 &
    Static & Sensor depth, calibrated cameras \\
    \midrule
    \multicolumn{6}{@{}l}{\textit{Single-view videos}} \\
    ObjAlive & Generated dynamic interactions &
    13.5K & 1 & Unconstrained & Predicted depth and cameras \\
    HOI4D & Real hand--object interactions &
    2.9K & 1 & Egocentric & Sensor depth, provided SLAM cameras \\
    \bottomrule
  \end{tabular}
\end{table*}

\paragraph{Baselines.}
For human--object interactions, we compare with EX-4D~\citep{hu2025ex},
GEN3C~\citep{ren2025gen3c}, and Vista4D~\citep{lin2026vista4d}, which use
depth-derived meshes, 3D caches, and 4D point clouds as geometric guidance,
respectively. Robotic comparisons include GEN3C, Vista4D, and
RoboNVS~\citep{cai2026beyond}, which uses depth-based guidance.
On DyCheck, we additionally compare with
TrajectoryCrafter~\citep{yu2025trajectorycrafter},
ReCamMaster~\citep{bai2025recammaster}, and
CamCloneMaster~\citep{luo2025camclonemaster}
(Section~\ref{sec:exp-dycheck}).
Further qualitative comparisons are provided in the appendix.

\begin{figure*}[!t]

  \centering
  \includegraphics[width=\textwidth]{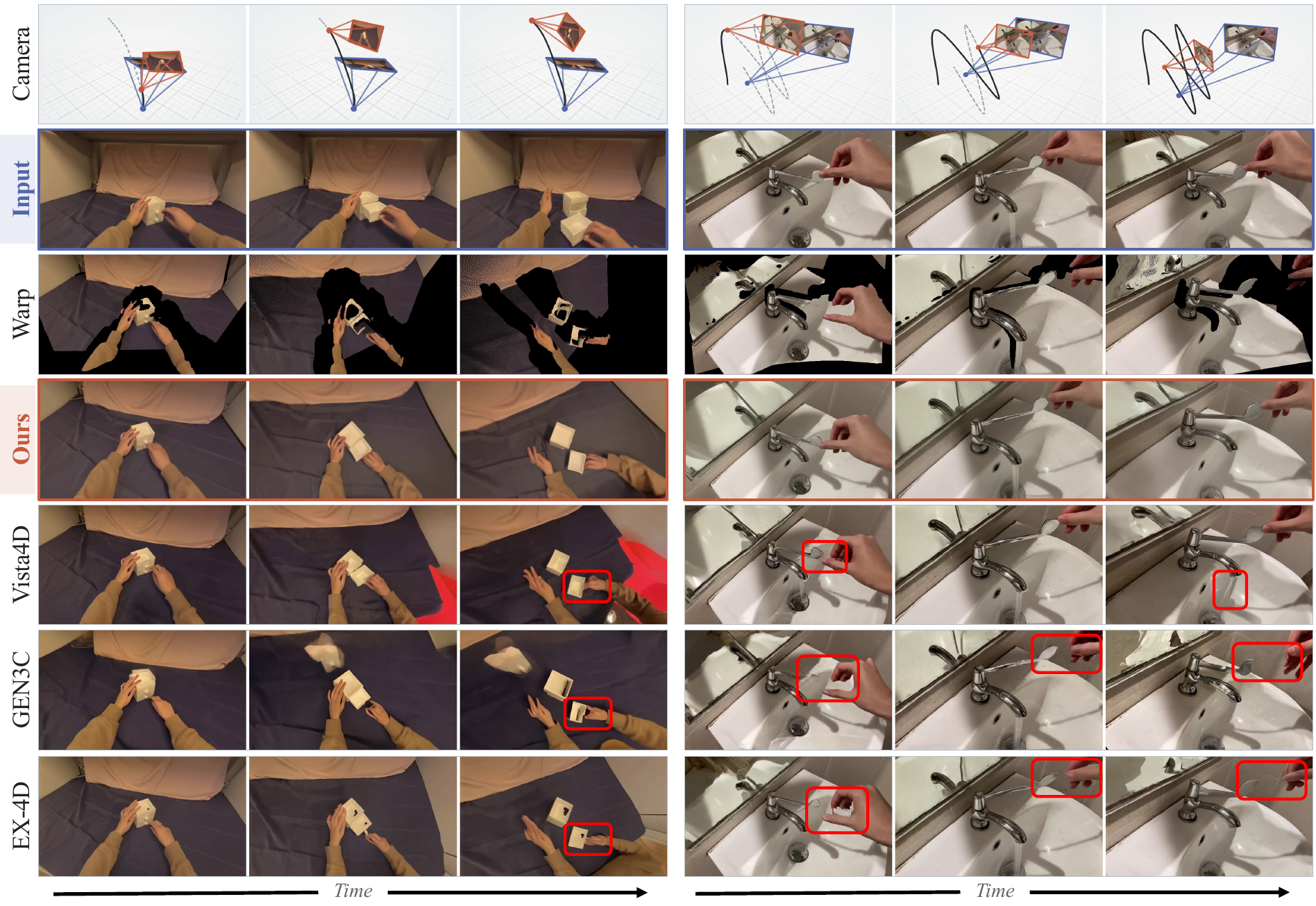}
  \caption{\textbf{Qualitative comparison on human--object interaction videos.}
  On \textit{drawer opening}~\citep{hoque2026egodex} and
    \textit{turning a faucet on and off}~\citep{song2024reacto},
    our method better preserves hand--object contact, object
    structure, and interaction state.
    Camera diagrams: blue for source, orange for target cameras. Additional results are in
Appendix~\ref{sec:appendix-hoi-comparisons}.}
  \label{fig:hoi-qualitative}
  
\end{figure*}

\paragraph{Evaluation datasets.}
We curate held-out human--object interaction clips from
EgoDex~\citep{hoque2026egodex}, M$^3$-VOS~\citep{chen2024m3vos_2025_CVPR},
SWITCH~\citep{cheng2025switch}, WhereToChange~\citep{mandikal2025spoc},
and real-world articulated-object videos~\citep{song2024reacto}.
These clips cover dexterous hand--object manipulation,
non-rigid deformation, topology changes, articulated motion,
fluid dynamics, and changes in appearance and object state.
Small or thin objects pose additional challenges under large
viewpoint changes.

Robotic evaluation uses held-out videos from DROID~\citep{khazatsky2024droid},
VITRA~\citep{li2025vitra}, ArmNetBench~\citep{selvaraj2026armnetbench},
RoboMIND~\citep{wu2024robomind}, and SynthVerse~\citep{zhao2026synthverse}.
We use source videos from fixed external viewpoints.
The evaluation covers different embodiments and both
single- and dual-arm manipulation, including pick-and-place,
insertion, and tool use.
We include full-body robot manipulation videos from prior work. 
Their sources and qualitative results appear in
Appendix~\ref{sec:appendix-robotics}.

For both domains, we use single-view inputs and object-centric
target trajectories without synchronized target-view ground truth.
We estimate source depth and cameras with DA3~\citep{lin2025depth},
except for SynthVerse (rendered depth and provided cameras) and
RoboMIND (sensor depth and reference intrinsics,
with an identity source pose).
For complementary quantitative evaluation, we also use
DyCheck~\citep{gao2022dynamic}, which provides synchronized
target-view ground truth (Section~\ref{sec:exp-dycheck}).

\phantomsection
\paragraph{Human evaluation.}
\label{sec:exp-human-evaluation}
We conduct blinded human evaluation with 21 participants.
Method comparisons use 25 held-out videos per domain;
the ObjAlive and robotic fine-tuning ablations each use
10 held-out videos from their respective domains.
Participants view the source video, a camera-motion reference,
and anonymized results, judging interaction fidelity,
visual quality, and camera control separately.
Method comparisons use four-way choices; ablations compare
two variants and additionally allow ``No clear difference.''
We report preference shares for each criterion, including
no-clear-difference responses in the ablation denominators.
Appendix~\ref{sec:appendix-human-evaluation} provides the
question wording and interface details.

\begin{table}[!htbp]
\centering
\small
\setlength{\tabcolsep}{3pt}
\caption{\textbf{Human evaluation of method comparisons and ablations.}
We report preference percentages from 21 participants on
25 videos per domain and 10 per ablation.
(a,b) Four-way preference shares.
(c) Preference for training with ObjAlive.
(d) No clear difference with versus without robotic fine-tuning.
Ablation percentages include ties in the denominator.
In (a,b): \tableranklegend.}
\label{tab:hoi-robotics-user-study}
\begin{tabular}{@{}lccclccZ@{}}
\toprule
\multicolumn{4}{c}{\textit{(a) Human--object interactions}}
& \multicolumn{4}{c}{\textit{(b) Robotic manipulation}} \\
\cmidrule(lr){1-4}\cmidrule(l){5-8}
Method & Interaction & Quality & Camera
& Method & Interaction & Quality & Camera \\
\midrule
EX-4D    & 6.1 & 5.3 & 8.2
& RoboNVS & 8.6 & 7.6 & 11.2 \\
GEN3C    & 8.8 & 7.8 & 9.3
& GEN3C   & 8.6 & 8.0 & 10.1 \\
Vista4D  & \tablesecond{13.5} & \tablesecond{17.7} & \tablesecond{16.8}
& Vista4D & \tablesecond{19.2} & \tablesecond{20.4} & \tablesecond{19.2} \\
\method{} (ours)
& \tablebest{71.6} & \tablebest{69.1} & \tablebest{65.7}
& \method{} (ours)
& \tablebest{63.6} & \tablebest{64.0} & \tablebest{59.4} \\
\midrule
\multicolumn{4}{c}{\textit{(c) ObjAlive ablation}}
& \multicolumn{4}{c}{\textit{(d) Robotic fine-tuning ablation}} \\
\cmidrule(lr){1-4}\cmidrule(l){5-8}
Response & Interaction & Quality & Camera
& Response & Interaction & Quality & Camera \\
\midrule
Prefer w/ & 69.0 & 72.4 & 57.1
& No clear diff. & 74.3 & 71.9 & 81.0 \\
\bottomrule
\end{tabular}
\end{table}

\subsection{Evaluation on Human and Robotic Interactions}
\label{sec:exp-interactions}

\paragraph{Human--object interactions.}
\label{sec:exp-hoi}

We evaluate whether methods can synthesize newly visible content
while preserving hand--object contact, object geometry, and
interaction state under object-centric camera motion.
Since synchronized target-view ground truth is unavailable, we conduct blinded four-way human evaluation
on 25 held-out HOI videos.
\method{} receives the highest preference shares for interaction
fidelity (71.6\%), visual quality (69.1\%), and camera control
(65.7\%) (Table~\ref{tab:hoi-robotics-user-study}(a)).

Figure~\ref{fig:hoi-qualitative} highlights failures under disocclusion
and inaccurate depth guidance. Competing methods distort the hands,
drawer housing, or pulled-out drawer; \method{} better preserves their
geometry and spatial relationships. In the faucet sequence, Vista4D
generates flowing water after shutoff, while GEN3C and EX-4D retain
finger--handle gaps introduced by depth errors in the geometric warp.
\method{} maintains finger--handle contact and shows the water stopping
when the faucet is turned off.

\begin{table}[!htbp]
\newcolumntype{M}{>{\raggedright\arraybackslash}m{88pt}}
\newcolumntype{N}{>{\centering\arraybackslash}m{45pt}}
\newcolumntype{H}{>{\centering\arraybackslash}m{78pt}}
\newcolumntype{J}{>{\columncolor{white}[\tabcolsep][0pt]\centering\arraybackslash}m{45pt}}
\centering
\small
\setlength{\tabcolsep}{2pt}
\renewcommand{\arraystretch}{1.08}
\caption{\textbf{Quantitative comparison on the evaluation videos.}
HOI and robotics each contain 25 videos; the first baseline is EX-4D on HOI and RoboNVS on robotics.
MEt3R uses only frames where every method's rotation error is below 5$^\circ$.
Hand PA-MPJPE is computed on HOI only. \tableranklegend.}
\label{tab:automatic-metrics}
\begin{tabular}{@{}MNNHNNNJ@{}}
\toprule
& \multicolumn{3}{c}{Consistency with the source}
& \multicolumn{4}{c}{Camera accuracy} \\
\cmidrule(lr){2-4}\cmidrule(l){5-8}
& \multicolumn{2}{c}{MEt3R$\downarrow$}
& \shortstack{Hand PA-MPJPE\\(mm)$\downarrow$}
& \multicolumn{2}{c}{Trans.\ err.\ $\downarrow$}
& \multicolumn{2}{c}{Rot.\ err.\ ($^\circ$)$\downarrow$} \\
\cmidrule(lr){2-3}\cmidrule(lr){4-4}\cmidrule(lr){5-6}\cmidrule(l){7-8}
Method & HOI & Robotics & HOI & HOI & Robotics & HOI & Robotics \\
\midrule
EX-4D / RoboNVS & 0.220 & \tablesecond{0.236} & 7.890 & 0.120 & 0.067 & 3.404 & \tablesecond{2.505} \\
GEN3C & 0.225 & 0.247 & 7.484 & 0.134 & \tablesecond{0.066} & 3.995 & 2.741 \\
Vista4D & \tablesecond{0.219} & 0.255 & \tablesecond{6.703} & \tablesecond{0.118} & 0.094 & \tablebest{3.262} & 3.809 \\
\midrule
\method{} (ours) & \tablebest{0.207} & \tablebest{0.231} & \tablebest{6.160} & \tablebest{0.116} & \tablebest{0.060} & \tablesecond{3.288} & \tablebest{2.496} \\
\bottomrule
\end{tabular}
\end{table}

\paragraph{Robotic manipulation.}
\label{sec:exp-robotics}

\begin{figure*}[tbp]
  \centering
  \includegraphics[width=\textwidth]{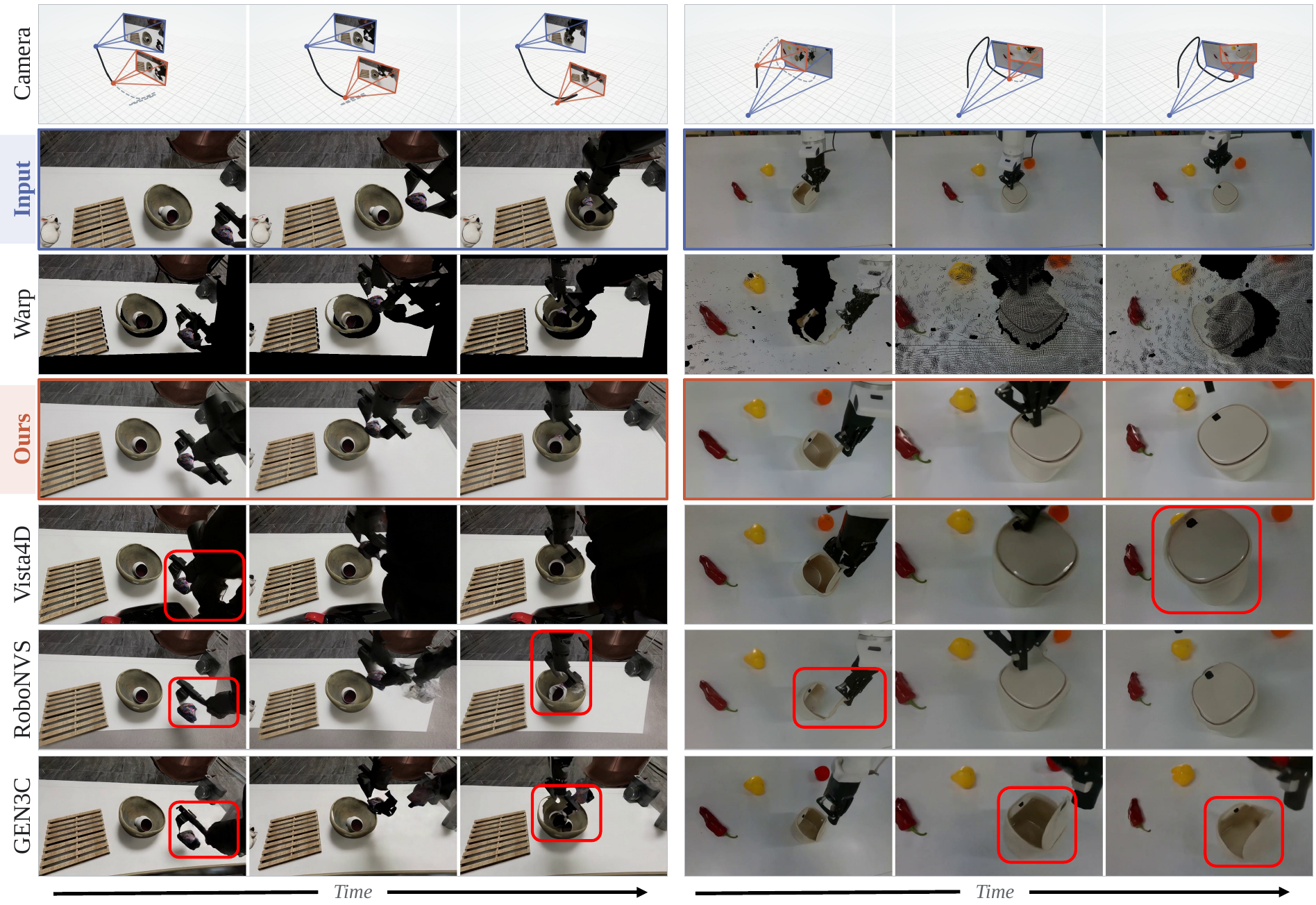}
  \caption{\textbf{Qualitative comparison on robotic manipulation videos.}
  The examples show \textit{object placement}~\citep{zhao2026synthverse} and
  \textit{bin closing}~\citep{wu2024robomind} under
  interaction-centric camera trajectories. Our method better preserves robot and object geometry,
  while red boxes highlight artifacts in baselines.
  See Appendix~\ref{sec:appendix-robotics} for more comparisons.}
  \label{fig:robotics-qualitative}
  
\end{figure*}

We further evaluate preservation of robot and object geometry
and gripper--object contact under viewpoint changes.
Without robot-specific fine-tuning, \method{} receives the
highest preference shares in blinded four-way evaluation
on 25 held-out robotic videos: 63.6\% for interaction fidelity,
64.0\% for visual quality, and 59.4\% for camera control
(Table~\ref{tab:hoi-robotics-user-study}(b)).
Figure~\ref{fig:robotics-qualitative} compares \method{} with
Vista4D, RoboNVS, and GEN3C.
In \textit{object placement}, competing methods distort the
robot arm, gripper, or held object; in \textit{bin closing},
they deform the lid or container.
\method{} more consistently preserves their geometry and
spatial relationships during manipulation.

To assess the benefit of robotic supervision,
we compare \method{} with a variant further fine-tuned
on a robotic training set.
In blinded evaluation on 10 held-out robotic videos, over
70\% of responses indicate no clear difference for each
criterion (Table~\ref{tab:hoi-robotics-user-study}(d)).
Larger or more diverse robotic datasets may still provide
benefits. Appendix~\ref{sec:appendix-robot-finetuning}
provides training details and qualitative comparisons.

\begin{figure}[tbp]
  \centering
  \includegraphics[width=0.91\linewidth]{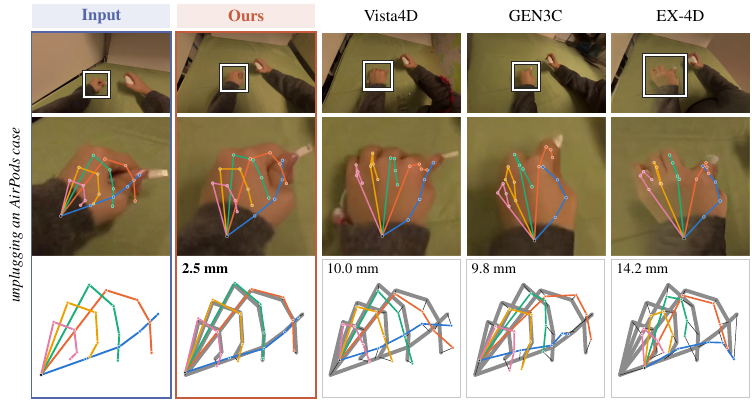}
  \caption{\textbf{Hand pose preservation under a new viewpoint.}
  On \textit{unplugging an AirPods case}~\citep{hoque2026egodex}, Ours keeps the pinch on the cable, while the baselines change the finger configuration. Top: the frame at the same time step in the input and in each output, with the evaluated hand boxed. Middle: zoom on this hand with keypoints estimated by HaMeR~\citep{pavlakos2024reconstructing}. Bottom: 3D hand joints after alignment, with each output (color) drawn over the input (gray) and its PA-MPJPE. Table~\ref{tab:automatic-metrics} reports the averages, and Appendix~\ref{sec:appendix-quantitative} shows more examples.}
  \label{fig:hand-articulation}
\end{figure}

\paragraph{Quantitative evaluation.}
We complement human preference with three metrics that need no target-view
ground truth (Table~\ref{tab:automatic-metrics}, with protocols in
Appendix~\ref{sec:appendix-quantitative}). MEt3R~\citep{asim2025met3r} measures multi-view consistency between the source and generated videos, and on human--object videos, PA-MPJPE between their 3D hand joints measures how well the hand pose is preserved. \method{} has the best MEt3R in both domains and reduces hand PA-MPJPE from 6.70\,mm for the best baseline to 6.16\,mm (Figure~\ref{fig:hand-articulation}). Its camera errors, estimated with Pi3X~\citep{wang2025pi}, are comparable to or lower
than those of the baselines.

\subsection{Novel-View Video Synthesis on DyCheck}
\label{sec:exp-dycheck}

\begin{figure}[!htbp]
  \centering
  \setlength{\tabcolsep}{1pt}
  \setlength{\fboxsep}{0pt}
  \newcommand{\dycheckpanel}[1]{\IfFileExists{#1}{\includegraphics[width=0.119\textwidth]{#1}}{\fbox{\rule{0pt}{0.159\textwidth}\rule{0.116\textwidth}{0pt}}}}
  \begin{tabular}{@{}*{8}{c}@{}}
    \makebox[0.119\textwidth]{\scriptsize ReCamMaster} &
    \makebox[0.119\textwidth]{\scriptsize CamCloneMaster} &
    \makebox[0.119\textwidth]{\scriptsize EX-4D} &
    \makebox[0.119\textwidth]{\scriptsize TrajectoryCrafter} &
    \makebox[0.119\textwidth]{\scriptsize GEN3C} &
    \makebox[0.119\textwidth]{\scriptsize Vista4D} &
    \makebox[0.119\textwidth]{\scriptsize Ours} &
    \makebox[0.119\textwidth]{\scriptsize Ground Truth} \\
    \dycheckpanel{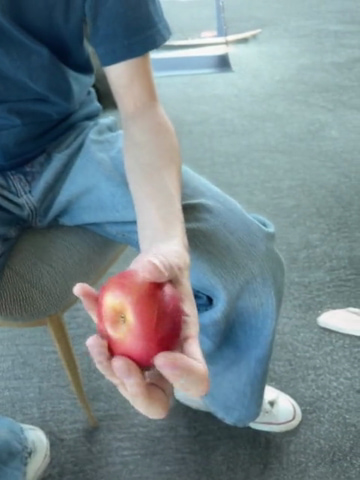} &
    \dycheckpanel{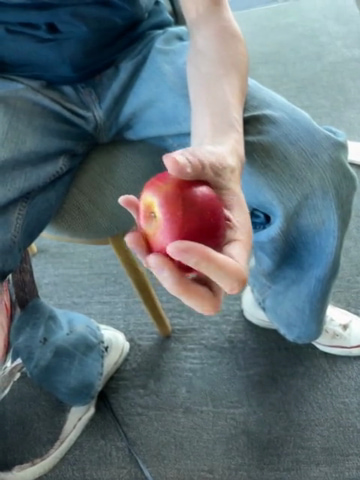} &
    \dycheckpanel{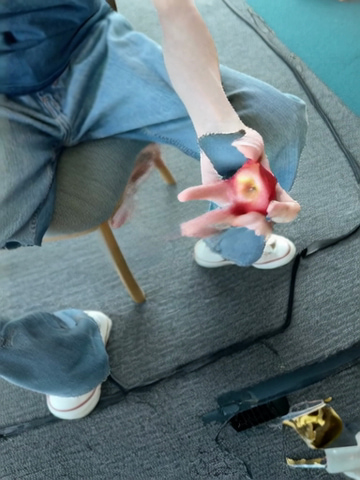} &
    \dycheckpanel{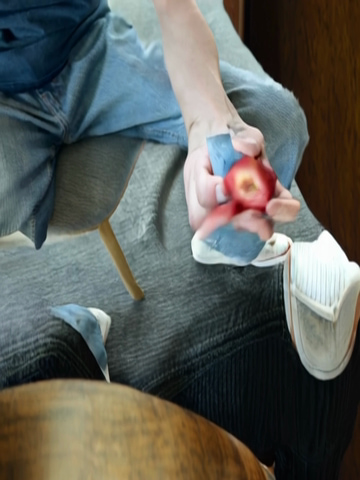} &
    \dycheckpanel{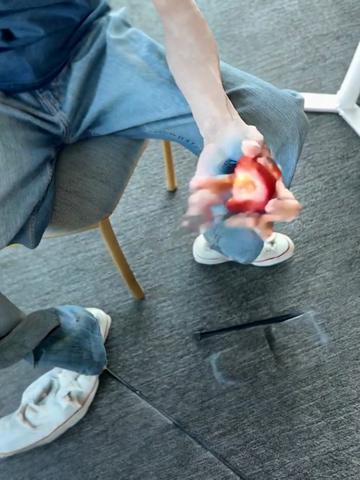} &
    \dycheckpanel{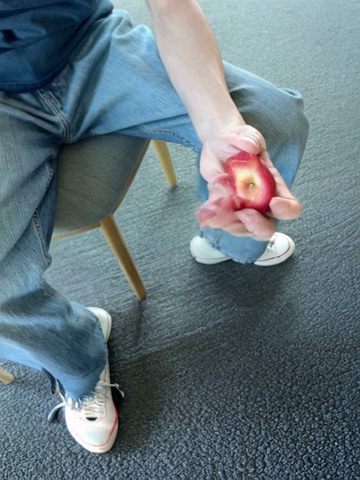} &
    \dycheckpanel{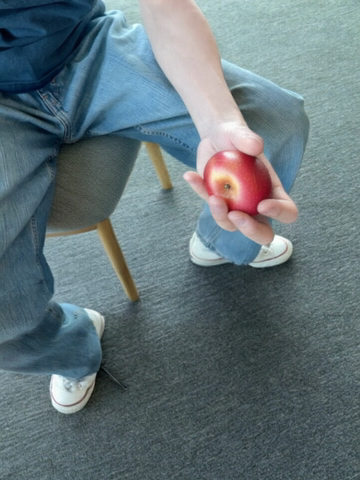} &
    \dycheckpanel{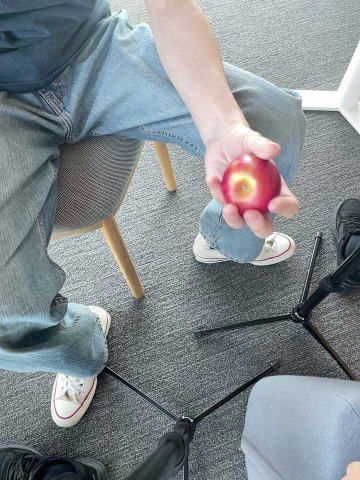} \\[2pt]
    \dycheckpanel{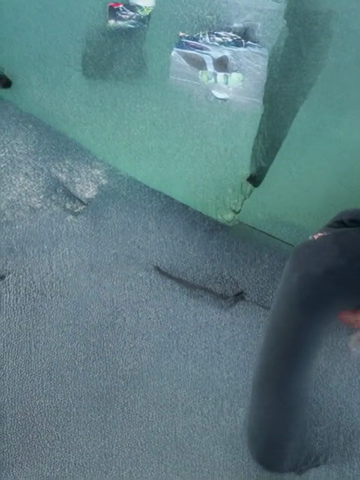} &
    \dycheckpanel{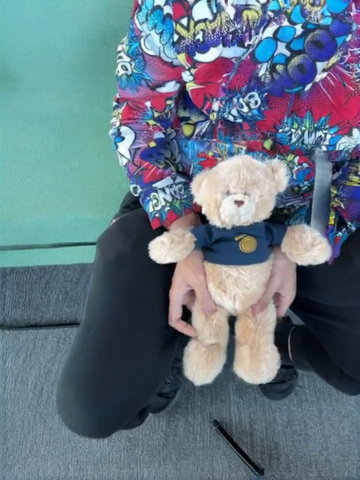} &
    \dycheckpanel{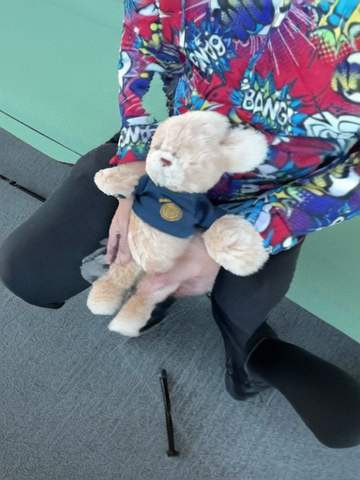} &
    \dycheckpanel{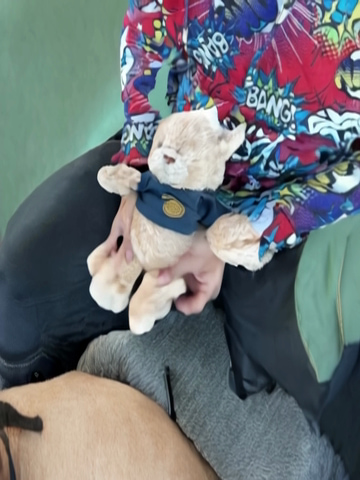} &
    \dycheckpanel{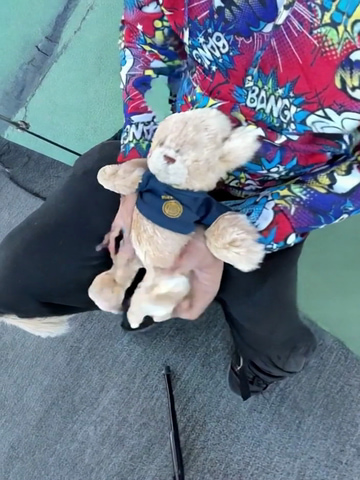} &
    \dycheckpanel{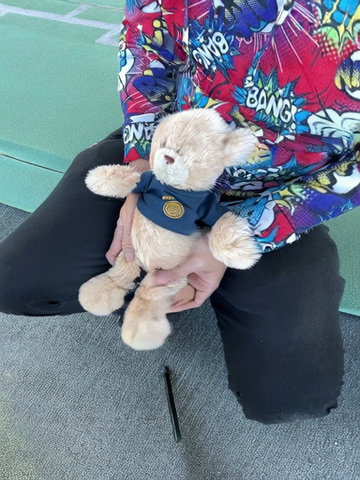} &
    \dycheckpanel{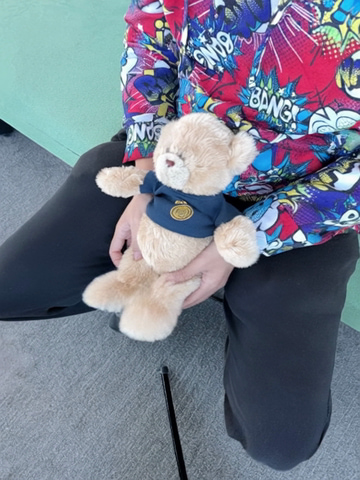} &
    \dycheckpanel{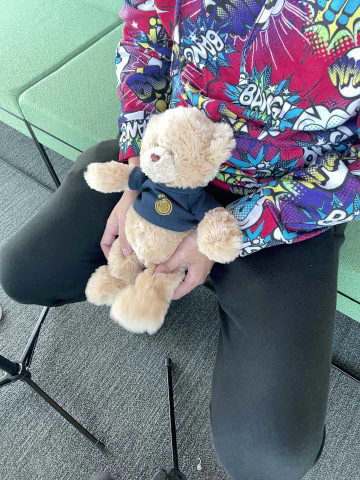}
  \end{tabular}
  \caption{\textbf{Qualitative comparison on DyCheck.} Each row shows the same target
  view and evaluation frame for all methods. Our method produces better results.}
  \label{fig:dycheck-qualitative}
\end{figure}

DyCheck~\citep{gao2022dynamic} complements the interaction-centric
evaluation with synchronized dynamic captures and ground-truth
target views for quantitative novel-view video synthesis evaluation.
All methods use the same source and target cameras, evaluation
frames, native-resolution ground truth, and co-visible masks.
Table~\ref{tab:dycheck} reports PSNR, SSIM, and LPIPS over the
full frame and co-visible regions; the prefix $m$ denotes
co-visible-region metrics.
\method{} achieves the highest PSNR and SSIM and the lowest
LPIPS in both settings, improving full-frame PSNR over
Vista4D by $0.69$\,dB.
Figure~\ref{fig:dycheck-qualitative} provides qualitative comparisons
on examples involving disocclusions, thin structures, and fast motion.
Each row shows the same target view and evaluation frame for
all methods.

\FloatBarrier
\begin{table}[!htbp]
  \centering
  \small
  \setlength{\tabcolsep}{3pt}
  \caption{\textbf{Novel-view video synthesis on DyCheck \citep{gao2022dynamic}.}}
  \label{tab:dycheck}
  \begin{tabular}{@{}lcccccZ@{}}
    \toprule
    Method & mPSNR$\uparrow$ & mSSIM$\uparrow$ & mLPIPS$\downarrow$ &
    PSNR$\uparrow$ & SSIM$\uparrow$ & LPIPS$\downarrow$ \\
    \midrule
    ReCamMaster \citep{bai2025recammaster} & 11.44 & 0.479 & 0.750 & 11.61 & 0.310 & 0.820 \\
    CamCloneMaster \citep{luo2025camclonemaster} & 10.89 & 0.460 & 0.710 & 11.03 & 0.283 & 0.779 \\
    TrajectoryCrafter \citep{yu2025trajectorycrafter} & 14.31 & 0.531 & 0.576 & 12.87 & 0.350 & 0.665 \\
    EX-4D \citep{hu2025ex} & 14.50 & 0.508 & 0.580 & 13.82 & 0.338 & 0.649 \\
    GEN3C \citep{ren2025gen3c} & 15.12 & \tablesecond{0.535} & 0.510 & 14.75 & \tablesecond{0.364} & 0.578 \\
    Vista4D \citep{lin2026vista4d} & \tablesecond{15.47} & \tablesecond{0.535} & \tablesecond{0.443} & \tablesecond{15.03} & 0.360 & \tablesecond{0.510} \\
    \midrule
    \method{} (ours) & \tablebest{16.01} & \tablebest{0.537} & \tablebest{0.428} & \tablebest{15.72} & \tablebest{0.369} & \tablebest{0.489} \\
    \bottomrule
  \end{tabular}
\end{table}

\subsection{Ablation: Contribution of ObjAlive}
\label{sec:exp-sv-ablation}

\begin{figure*}[!htbp]
  \centering
  \includegraphics[width=\textwidth]{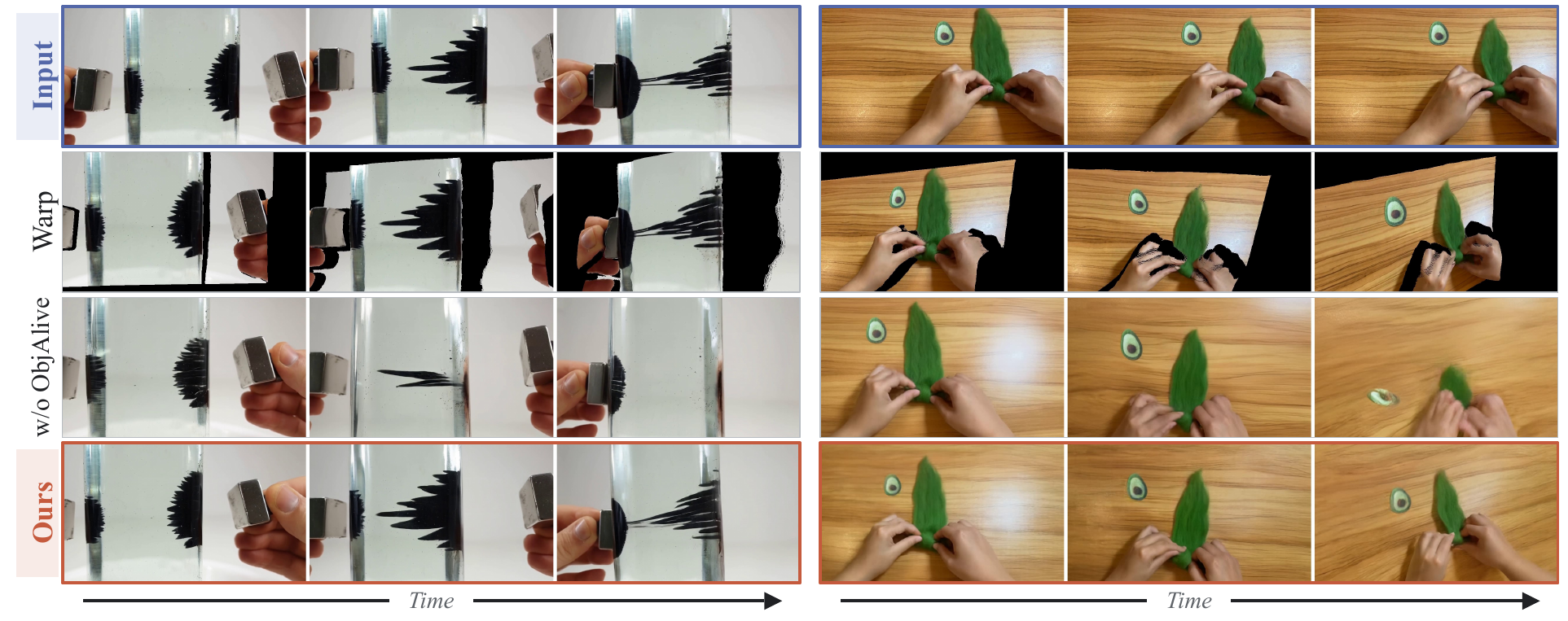}
  \caption{\textbf{Ablation of ObjAlive.} Training with ObjAlive improves preservation of
    evolving fluid structures in \textit{manipulating magnetic fluid}~\citep{chen2024m3vos_2025_CVPR}, and non-rigid deformation and hand--object contact in
    \textit{rolling a fiber bundle}~\citep{chen2024m3vos_2025_CVPR}.}
  \label{fig:sv-comparison}
\end{figure*}

We compare the full model with a step-matched variant trained without
ObjAlive, keeping the architecture, initialization, multi-view
training data, and real single-view HOI4D videos fixed.
In a blinded study on 10 held-out HOI videos with identical
target trajectories for both variants, the full model is preferred
in 69.0\% of responses for interaction fidelity, 72.4\% for visual
quality, and 57.1\% for camera control
(Table~\ref{tab:hoi-robotics-user-study}(c)).
It also has lower MEt3R and hand PA-MPJPE (Table~\ref{tab:objalive-metrics}).
Figure~\ref{fig:sv-comparison} illustrates these improvements.
In \textit{manipulating magnetic fluid}, the full model preserves
extended fluid structures and fine detail that the variant without
ObjAlive loses.
In \textit{rolling a fiber bundle}, it more faithfully captures
the bundle's deformation while maintaining hand--object contact.

\begin{figure}[tbp]

  \centering
  \includegraphics[width=\linewidth]{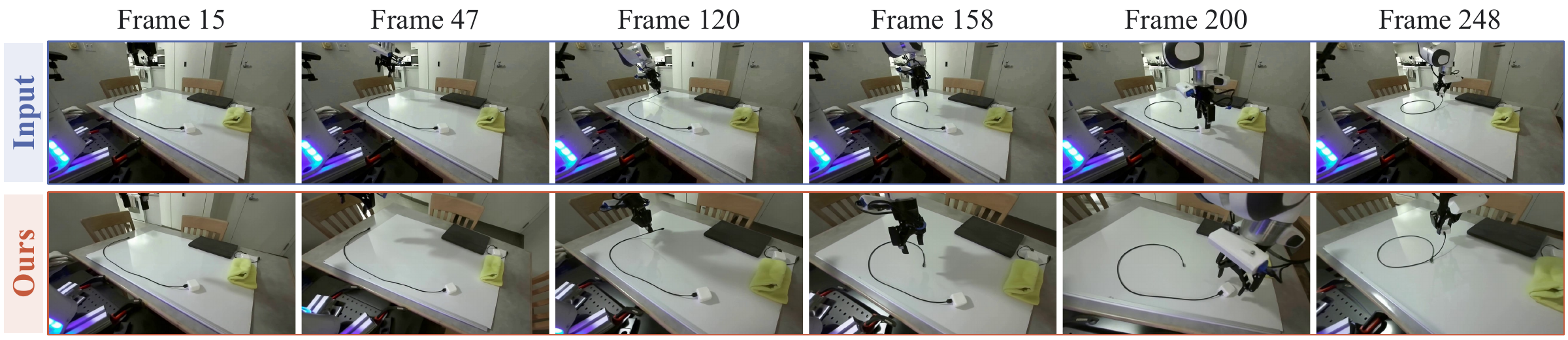}
  \caption{\textbf{Long-video camera control on
  \textit{coiling a charging cable}~\citep{khazatsky2024droid}.}
  Source and generated frames are shown at six matched timestamps.}
  \label{fig:long-video}
  
\end{figure}

\begin{figure}[tbp]

  \centering
  \setlength{\abovecaptionskip}{4pt}
  \includegraphics[width=\linewidth]{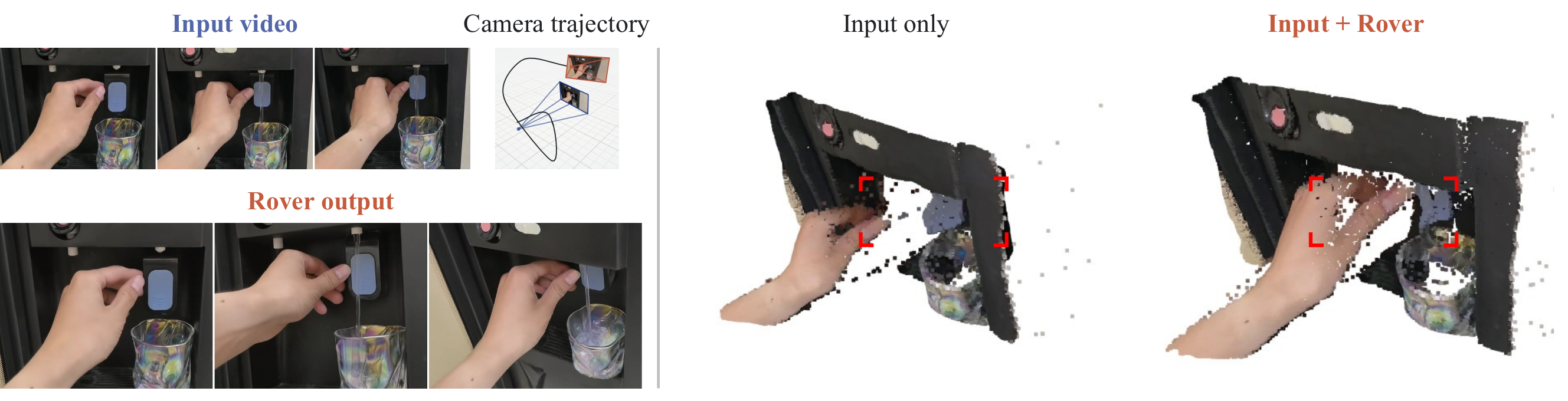}
  \caption{\textbf{Generated views for 4D reconstruction.}
  Joint reconstruction with a \method{}-generated video reduces
  the apparent hand--lever gap compared with source-only
  reconstruction. Both visualizations show only source-view
  points from the same inspection camera, without static merging.}
  \label{fig:reconstruction-application}
   
\end{figure}

\subsection{Applications}
\label{sec:exp-extensions}

\paragraph{Long-video reshooting.}
\label{sec:exp-long-video}
Using the history-conditioned model
(Section~\ref{sec:method-long-video}), we reshoot an
$259$-frame video across overlapping windows.
In Figure~\ref{fig:long-video}, generated views preserve
robot-arm geometry and cable structure while completing
newly revealed background regions under changing viewpoints.

\paragraph{Qualitative 4D reconstruction.}
\label{sec:exp-reconstruction}
We explore generated views for 4D reconstruction by applying
the same model~\citep{jiang2026omnix} to the source video
alone or jointly with a \method{}-generated view.
Both visualizations render only source-view points under the
same inspection camera, with static merging disabled.
Joint reconstruction shows a smaller apparent hand--lever gap,
more consistent with observed contact
(Figure~\ref{fig:reconstruction-application}).
Appendix~\ref{sec:appendix-reconstruction} provides implementation details and more examples.

\section{Conclusion}
\label{sec:conclusion}

We present \method{} for interaction-preserving video reshooting
along specified camera trajectories. Through ObjAlive,
we distill interaction and dynamics priors from a pretrained video
generator using I2V-generated training videos.
Qualitative comparisons and a controlled ablation demonstrate
improved preservation of contact and non-rigid dynamics.
Our model also generalizes to robotic manipulation without
robot-specific fine-tuning. These findings support generated videos
as a practical source of
training data for reshooting without synchronized capture of each
new event.

\FloatBarrier

\begingroup
\titleformat{name=\section,numberless}
  {\Large\bfseries\headingfont}{}{0pt}{#1}[]
\section*{Acknowledgments}
A special thanks to Tianye Li, Xiufeng Huang, Jingnan Gao, and Liyuan Zhu for their
thoughtful insights and helpful discussions.
\par
\endgroup

\clearpage
{\small
\bibliographystyle{unsrtnat}
\bibliography{references}
}

\clearpage
\appendix
\etocdepthtag.toc{appendix}
\begingroup
  \etocsettagdepth{main}{none}
  \etocsettagdepth{appendix}{subsection}
  \etocstandardlines
  \etocsettocstyle{\section*{Appendix Contents}}{}
  \hypersetup{linktoc=all}
  \tableofcontents
\endgroup
\clearpage

\section{Implementation Details}
\label{sec:appendix-implementation}

\subsection{Model Architecture}
\label{sec:appendix-architecture}

\paragraph{Source video and warp conditioning.}
The frozen video VAE produces 16-channel latents with a spatial
downsampling factor of eight and a temporal length of
$N_\ell=1+(N-1)/4$.
A 49-frame clip therefore yields 13 latent frames.
The target input concatenates 16 noisy-target channels,
four warp-conditioning mask channels, and 16 warp channels,
giving 36 channels in total.
The warp-conditioning mask is uniformly one when the warp
condition is retained and uniformly zero when it is dropped.
It is represented on the latent grid across four channels
and does not encode per-pixel visibility.
The source input projection is initialized by copying the
pretrained target-projection weights associated with the
16 noisy-target latent channels.
It tokenizes the 16-channel source latent and remains frozen,
while a learned mask embedding encodes source validity.
The first source frame is encoded by a frozen CLIP image encoder,
and its embeddings are supplied to the pretrained image
cross-attention branch.

\paragraph{Camera and coordinate encoders.}
We express source and target camera-to-world poses relative
to the first target camera:
$\widetilde{P}_t^a=(P_0^{\mathrm{tgt}})^{-1}P_t^a$,
where $a\in\{\mathrm{src},\mathrm{tgt}\}$.
For each pixel, we compute the Pl\"ucker
ray~\citep{he2024cameractrl,sitzmann2021light}
$\mathbf{r}=(\mathbf{o}\times\mathbf{d},\mathbf{d})$,
where $\mathbf{o}$ is the camera center and $\mathbf{d}$ is
the normalized viewing direction in this shared frame.
We sample one six-dimensional Pl\"ucker ray per DiT token,
with temporal sampling aligned to the VAE latent frames.

Source coordinate maps combine UV coordinates normalized to
$[-1,1]$ with source depth.
Warped coordinate maps combine reprojected source UV coordinates
with depth in the target-camera coordinate system.
Source and warped depths are independently min--max normalized
to $[-1,1]$ over their respective clips, using only valid
locations for warped depth.
Both maps are packed directly onto the token grid without
passing through the video VAE.
Each DiT block has its own linear layer for rays and
sinusoidal encoding followed by two linear layers for coordinates.
Within each block, the encoders are shared between source
and target tokens.
The ray projections and the final coordinate-encoder layers
are zero-initialized, so both branches initially output
zero embeddings.

\paragraph{Token sequence and positional encoding.}
DiT patchification uses $1\times2\times2$ latent patches.
We concatenate target tokens followed by source tokens,
with no separate warp segment.
Compared with Vista4D's three-segment
design~\citep{lin2026vista4d}, our two-segment layout reduces
sequence length and self-attention computation at matched
clip lengths and token resolutions.
The query and key projections in
Equation~\ref{eq:method-geometry-attention} are followed by
the backbone's query/key normalization and
RoPE~\citep{su2024roformer}.
Source and target tokens share spatial RoPE indices,
while the source stream's temporal indices are offset
relative to the target stream to distinguish the two segments.

\subsection{Training Configuration}
\label{sec:appendix-training}

\paragraph{Condition dropout.}
We independently drop the source and warp conditions with
probability $0.1$, replacing the corresponding latent with
random noise and setting its conditioning mask to zero.
The associated coordinate embeddings are also disabled,
while Pl\"ucker ray conditioning is retained.

\paragraph{Optimization.}
We use AdamW with a two-stage training schedule: 3,500 optimizer
steps on 17-frame clips, followed by 1,500 steps on 49-frame clips.
Both stages use an effective global batch size of 128 across
128 NVIDIA A100 GPUs.
The learning rate is linearly warmed up over the first 5\%
of each stage and then held constant at $10^{-5}$ and
$5\times10^{-6}$ for the 17- and 49-frame stages, respectively.
We optimize the self-attention layers, source-validity embeddings,
camera and coordinate encoders, and the weights
associated with the conditioning channels of the target input
projection.
The source input projection and the target projection's
noisy-latent weights remain frozen.
The 49-frame stage starts from the 17-frame checkpoint,
retaining all learned conditioning parameters without
reinitialization.

\subsection{Training Data Preparation}
\label{sec:appendix-data}
\label{sec:appendix-data-geometry}

\paragraph{Depth and camera sources.}
We use rendered or sensor depth with the corresponding
ground-truth, calibrated, or SLAM-estimated camera parameters
for the datasets using provided geometry in
Table~\ref{tab:training_video_data}.
For ObjAlive, we estimate depth and camera parameters
from the generated RGB videos using
Depth Anything 3 (DA3)~\citep{lin2025depth}
before constructing double-reprojection pairs.

\paragraph{MultiCamVideo preprocessing.}
We estimate depth and camera parameters for MultiCamVideo
using DA3, with RGB videos as the only input.
Synchronized views are grouped by timestamp and processed
in overlapping multi-camera windows.
We align the window-wise reconstructions using DA3-Streaming,
updating camera poses and depth scales to obtain a shared
scene-level coordinate system.
Finally, we apply temporal smoothing to the per-camera
estimates to reduce jitter.

\subsection{Sampling and Guidance}
\label{sec:appendix-sampling}

We generate 49-frame videos at a resolution of $832\times480$
using 50 sampling steps and an empty text prompt.
Source-video and warp classifier-free guidance
(CFG)~\citep{ho2022classifier} are controlled independently.
A guidance scale of $1$ retains the corresponding condition
without additional guidance.
For source CFG, the source-dropped branch uses fixed-seed
noise in place of the source latent and a zero source mask.
Appendix~\ref{sec:appendix-cfg} examines the effects
of varying these scales.

\subsection{Long-Video Generation}
\label{sec:appendix-long-video}

\paragraph{History-conditioned fine-tuning.}
We fine-tune our base model to generate target videos conditioned
on a history prefix.
During training, the prefix is taken from the ground-truth target
video and encoded with the frozen video VAE.
We then apply noise augmentation to the history latents to expose
the model to imperfect history conditions.
This augmentation affects only the history condition; the clean
target latents used to define the flow-matching objective remain
unchanged.
The loss is applied only to target latents outside the prefix.
Source frames, camera conditions, and warps remain aligned with
the current training window.
The same fine-tuned checkpoint is used for all inference windows.

\paragraph{Window schedule and sampling.}
We use 49-frame windows with a 17-frame overlap, advancing by
32 frames per window.
The first window is generated without a history prefix.
For each subsequent window, overlapping frames are selected from
the preceding output by their global frame indices and encoded
into five history latent frames.
We retain the earlier RGB outputs at overlapping timestamps
and append only newly generated frames.

\paragraph{Static background memory.}
We estimate geometry from generated views using Pi3X~\citep{wang2025pi},
with source depth and the supplied camera parameters as priors.
After aligning depth scales using static source regions,
we accumulate the reconstructed background in a shared
coordinate system.
SAM3~\citep{carion2025sam3segmentconcepts} masks exclude dynamic objects
from this memory. We render the memory at subsequent target viewpoints and use
it only to fill missing regions in the current source warp,
preserving valid source observations.
Figure~\ref{fig:appendix-memory} illustrates how this memory
helps preserve background details across generation windows
through a comparison with and without memory.

\section{Additional Evaluation Details}
\label{sec:appendix-evaluation}

\subsection{Human Evaluation}
\label{sec:appendix-human-evaluation}

\begin{figure}[tbp]
    \centering
    \includegraphics[width=\linewidth]
    {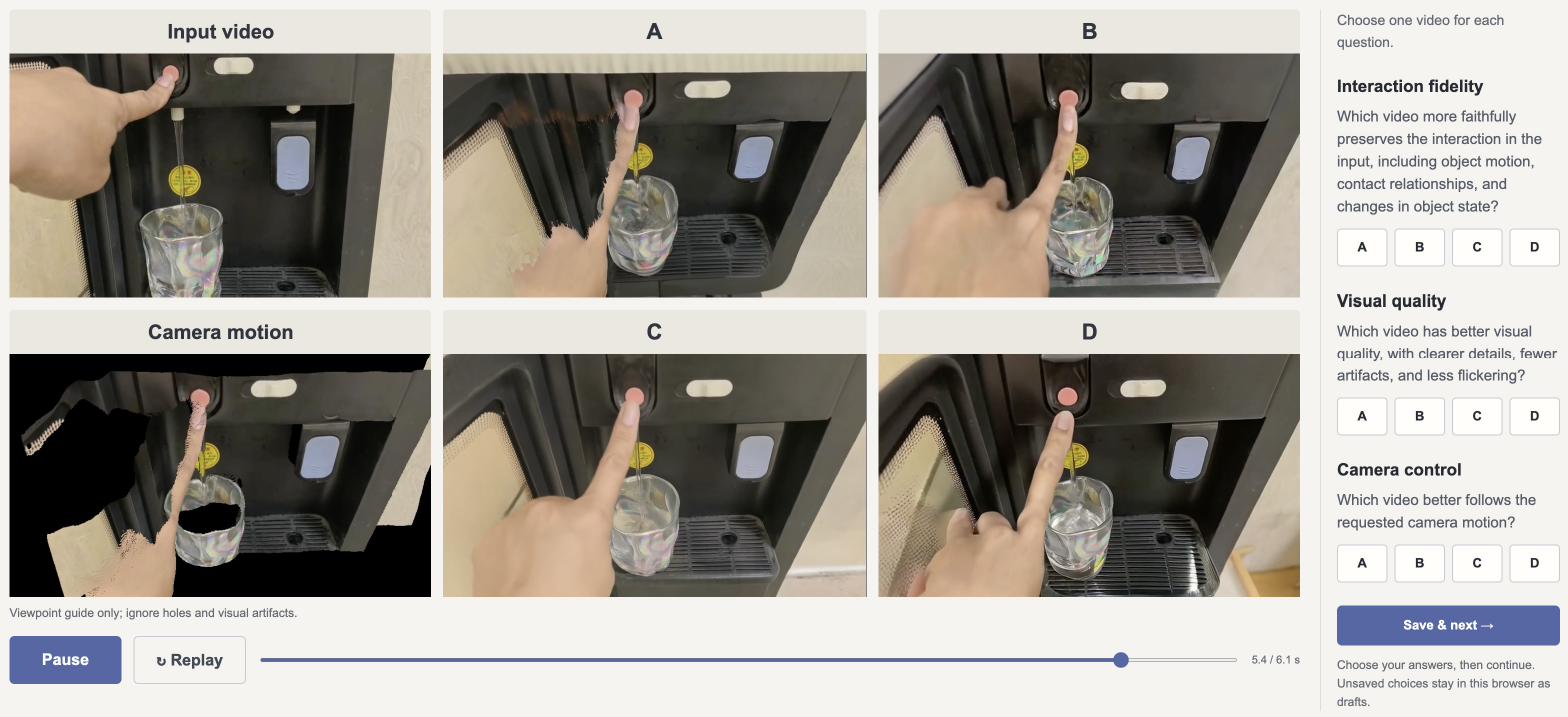}
    \caption{\textbf{Interface for blinded human evaluation.}
    Participants view the source video, a camera-motion reference,
    and four anonymized candidate videos (A--D), then select their
    preferred result separately for interaction fidelity, visual
    quality, and camera control.}
    \label{fig:human-evaluation-interface}
\end{figure}

\paragraph{Study design.}
Section~\ref{sec:exp-human-evaluation} summarizes the participant
pool and study groups.
We design the target camera trajectories based on Vista4D's
camera-control interface~\citep{lin2026vista4d}.
For each example, participants view the source video,
a camera-motion reference, and candidate results generated
under the same target camera trajectory.
Videos play synchronously and loop, with pause and replay
controls available.
The camera-motion reference serves only as a viewpoint guide;
participants are instructed to ignore its holes and visual artifacts.
Figure~\ref{fig:human-evaluation-interface} shows the interface
for the four-way comparisons.

\paragraph{Evaluation criteria.}
Participants make a separate choice for each of three questions:
\begin{enumerate}
    \item \textbf{Interaction fidelity.}
    Which video more faithfully preserves the interaction
    in the input, including object motion, contact relationships,
    and changes in object state?

    \item \textbf{Visual quality.}
    Which video has better visual quality, with clearer details,
    fewer artifacts, and less flickering?

    \item \textbf{Camera control.}
    Which video better follows the requested camera motion?
\end{enumerate}

\paragraph{Voting and reporting.}
Method comparisons present four candidate results per example,
and participants select their preferred result for each criterion.
Ablations present two variants and additionally allow an
``About the same'' response, reported as ``No clear difference''
in our results.
We compute preference shares separately for each criterion
and study group using the collected responses.
For ablations, the denominator includes
``No clear difference'' responses.
Table~\ref{tab:hoi-robotics-user-study}(a,b) reports four-way
preference shares.
Panel (c) reports preference for the model trained with
ObjAlive, while panel (d) reports the share of responses
indicating no clear difference with and without robotic
fine-tuning.

\Needspace{6\baselineskip}
\subsection{DyCheck Results by Viewpoint Change and Disocclusion}
\label{sec:appendix-dycheck-breakdown}

\paragraph{Viewpoint change and disocclusion.}
We split all scored frames into tertiles of three factors: the source--target rotation, the camera translation normalized by the median scene depth, and the fraction of target pixels not co-visible in the source. The three bins of each factor contain 536, 537, and 536 frames, respectively. Because the co-visible metrics exclude these pixels, Table~\ref{tab:dycheck-breakdown} reports full-frame metrics. Among the methods reported in the table, \method{} achieves the highest PSNR and lowest LPIPS in all nine bins, and the highest SSIM in six of the nine bins.

\begin{table}[tbp]
\centering
\small
\setlength{\tabcolsep}{3.2pt}
\caption{\textbf{DyCheck results by viewpoint change and disocclusion.}
Full-frame metrics in tertile bins of each factor, for the two
strongest baselines and ours. Translation is normalized by the median scene depth.
Not co-visible is the fraction of target pixels that are not visible in the source.}
\label{tab:dycheck-breakdown}
\begin{tabular}{@{}llccccccccZ@{}}
\toprule
& & \multicolumn{3}{c}{PSNR$\uparrow$} & \multicolumn{3}{c}{SSIM$\uparrow$} & \multicolumn{3}{c}{LPIPS$\downarrow$} \\
\cmidrule(lr){3-5} \cmidrule(lr){6-8} \cmidrule(l){9-11}
Factor & Bin & Vista4D & GEN3C & Ours & Vista4D & GEN3C & Ours & Vista4D & GEN3C & Ours \\
\midrule
\multirow{3}{*}{Rotation}
 & 1--33$^\circ$  & \tablesecond{15.97} & 15.56 & \tablebest{16.22} & \tablebest{0.410} & \tablesecond{0.407} & \tablesecond{0.407} & \tablesecond{0.431} & 0.517 & \tablebest{0.420} \\
 & 33--40$^\circ$ & \tablesecond{14.90} & 14.81 & \tablebest{15.71} & 0.399 & \tablesecond{0.412} & \tablebest{0.416} & \tablesecond{0.497} & 0.560 & \tablebest{0.467} \\
 & 40--57$^\circ$ & 13.87 & \tablesecond{13.92} & \tablebest{14.90} & 0.299 & \tablesecond{0.314} & \tablebest{0.320} & \tablesecond{0.584} & 0.644 & \tablebest{0.553} \\
\midrule
\multirow{3}{*}{\shortstack[l]{Translation\\/ depth}}
 & 0.13--0.40 & \tablesecond{16.09} & 15.85 & \tablebest{16.48} & \tablesecond{0.405} & \tablebest{0.411} & 0.402 & \tablesecond{0.442} & 0.514 & \tablebest{0.428} \\
 & 0.40--0.60 & \tablesecond{15.19} & 14.79 & \tablebest{16.14} & 0.394 & \tablesecond{0.401} & \tablebest{0.410} & \tablesecond{0.478} & 0.546 & \tablebest{0.450} \\
 & 0.60--0.83 & 13.45 & \tablesecond{13.65} & \tablebest{14.21} & 0.310 & \tablesecond{0.322} & \tablebest{0.332} & \tablesecond{0.592} & 0.661 & \tablebest{0.562} \\
\midrule
\multirow{3}{*}{\shortstack[l]{Not\\co-visible}}
 & 3--24\%  & \tablesecond{16.00} & 15.75 & \tablebest{16.45} & 0.422 & \tablesecond{0.425} & \tablebest{0.427} & \tablesecond{0.392} & 0.485 & \tablebest{0.379} \\
 & 24--33\% & \tablesecond{15.47} & 15.03 & \tablebest{16.31} & 0.378 & \tablebest{0.395} & \tablesecond{0.385} & \tablesecond{0.487} & 0.544 & \tablebest{0.459} \\
 & 33--45\% & 13.27 & \tablesecond{13.51} & \tablebest{14.07} & 0.309 & \tablesecond{0.314} & \tablebest{0.332} & \tablesecond{0.632} & 0.692 & \tablebest{0.603} \\
\bottomrule
\end{tabular}
\vspace{-8pt}
\end{table}

\subsection{Quantitative Evaluation on Interaction Videos}
\label{sec:appendix-quantitative}
 
Table~\ref{tab:automatic-metrics} reports three metrics that need no target-view ground truth on our 25 human--object and 25 robotic evaluation clips. This section describes how each is computed.
 
\paragraph{MEt3R.}
MEt3R~\citep{asim2025met3r} measures whether two images are consistent with one 3D scene. We use its default settings and compare each source frame with the generated frame at the same time step. MEt3R is lower when the viewpoint changes less and is zero for a copy of the
source. We therefore keep only frames in which the rotation error of every method is below 5$^\circ$, which retains 65\% of the human--object frames and 76\% of the robotic frames. Scores are averaged within each clip and then over the clips that have such frames (23 human--object and 22 robotic clips).
 
\begin{figure}[tbp]
  \vspace*{14pt}
  \centering
  \includegraphics[width=0.91\linewidth]{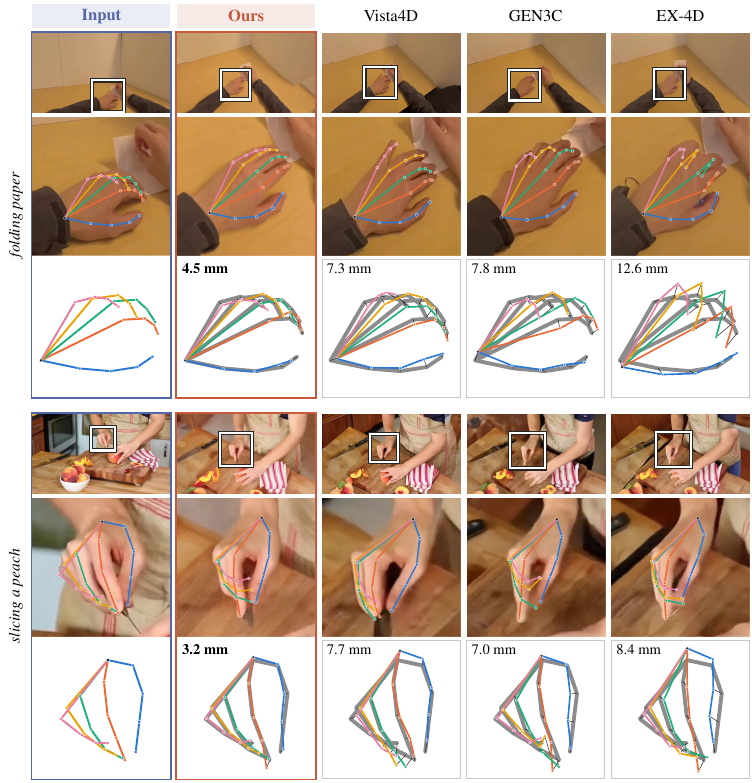}
  \caption{\textbf{More examples of hand pose preservation.}
  In \textit{folding paper}~\citep{hoque2026egodex}, Ours keeps the flat hand on the paper,
  and in \textit{slicing a peach}~\citep{mandikal2025spoc}, it keeps the finger configuration
  of the cutting hand, while the baselines change the finger configuration. The layout follows Figure~\ref{fig:hand-articulation}.}
  \vspace{14pt}
  \label{fig:appendix-hand-articulation}
\end{figure}

\vspace{-6pt}
\paragraph{Hand pose.}
We detect hands with the WiLoR~\citep{potamias2025wilor} detector, keep source hands with confidence at least 0.5, and match each to the same-side hand in the generated frame at the same time step (confidence at least 0.25). HaMeR~\citep{pavlakos2024reconstructing} estimates 21 3D joints for each hand, and PA-MPJPE is the mean joint error after a similarity alignment, which removes viewpoint, position, and scale. We score only the source hands detected in every output (84\% of all source hands), so all methods are compared on the same hands. One human--object
clip has no detected hand and is excluded. Errors are averaged within each clip and then over clips. Figure~\ref{fig:appendix-hand-articulation} shows two more examples.

\paragraph{Camera accuracy.}
Following Vista4D~\citep{lin2026vista4d}, we estimate the cameras of each generated video with Pi3X~\citep{wang2025pi}, align them to the target cameras through the source video, and report the mean per-frame rotation error and L2 translation error. Because the source camera is static in 38 of the 50 clips, we align with the source camera orientations and depth instead of the camera centers used by Vista4D.

\subsection{Inference Time}
\label{sec:appendix-runtime}

Table~\ref{tab:inference-time} reports runtimes from completed
evaluation runs, with one NVIDIA A100 GPU allocated per video.
All configurations use 50 sampling steps except GEN3C,
which uses two generation calls with 35 steps each.
For GEN3C, we report the combined time of these model calls.
Other timings cover denoising only, excluding geometry
preparation, model initialization, VAE encoding and decoding,
and video export.

\begin{table}[t]
  \centering
  \small
  \setlength{\tabcolsep}{3pt}
  \caption{\textbf{Recorded inference times.}
  Times are medians in minutes from completed evaluation runs.}
  \label{tab:inference-time}
  \begin{tabular}{@{}llcr@{}}
    \toprule
    Method & Base model & Resolution & Time (min) \\
    \midrule
    ReCamMaster
      & Wan2.1-T2V-1.3B
      & $832\times480$ & 8.57 \\
    CamCloneMaster
      & Wan2.1-T2V-1.3B
      & $832\times480$ & 17.68 \\
    TrajectoryCrafter
      & CogVideoX-Fun-5B
      & $672\times384$ & 2.43 \\
    EX-4D
      & Wan2.1-I2V-14B
      & $672\times384$ & 7.68 \\
    GEN3C
      & Cosmos-1.0-Diffusion-7B-Video2World
      & $1280\times704$ & 27.81 \\
    Vista4D
      & Wan2.1-T2V-14B
      & $672\times384$ & 20.13 \\
    RoboNVS
      & Wan2.1-I2V-14B
      & $832\times480$ & 6.85 \\
    \midrule
    \method{} (no CFG)
      & Wan2.1-I2V-14B
      & $832\times480$ & 11.01 \\
    \method{} (source CFG $1.5$)
      & Wan2.1-I2V-14B
      & $832\times480$ & 22.00 \\
    \bottomrule
  \end{tabular}
\end{table}

\section{Additional Ablation Studies}
\label{sec:appendix-ablations}

\subsection{Contribution of ObjAlive}
\label{sec:appendix-objalive-ablation}

\begin{figure}[tbp]
  \centering
  \includegraphics[width=\textwidth]
{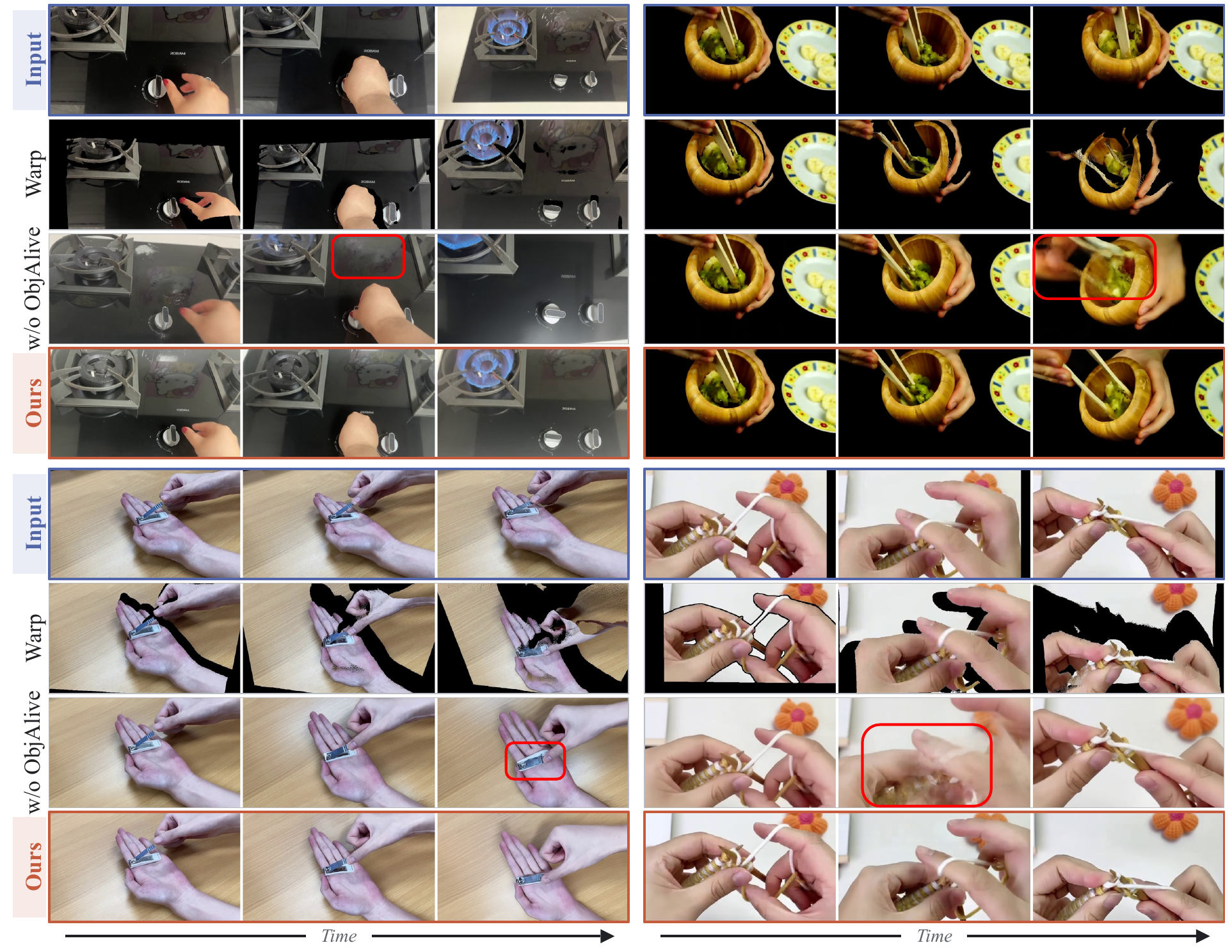}
  \caption{\textbf{Additional qualitative results for the
  ObjAlive ablation.}
  From left to right, the top pair shows \textit{lighting a gas stove}~\citep{cheng2025switch}
  and \textit{smashing fruit}~\citep{chen2024m3vos_2025_CVPR}; the bottom pair shows
  \textit{pressing a nail clipper}~\citep{song2024reacto} and \textit{knitting}~\citep{chen2024m3vos_2025_CVPR}. Including ObjAlive reduces artifacts in hands and manipulated
objects while better preserving interaction dynamics under viewpoint changes.}
  \label{fig:appendix-objalive}
\end{figure}

Figure~\ref{fig:appendix-objalive} extends the comparison in
Section~\ref{sec:exp-sv-ablation} to four additional interactions.
In \textit{lighting a gas stove}, the model without ObjAlive
changes the stove's appearance and introduces a flame before it appears
in the input, whereas the full model more faithfully preserves the
ignition state.
In \textit{smashing fruit} and \textit{knitting}, removing
ObjAlive produces blurred or distorted hands during manipulation.
The full model retains clearer hand geometry and thin tool structures,
including the knitting needles and yarn.
In \textit{pressing a nail clipper}, the full model more consistently
preserves the clipper's structure and fingertip contact as the viewpoint changes. These results complement the non-rigid motion examples in the main paper with object-state changes and fine-grained hand--tool interactions.

On 10 held-out HOI videos, blinded human evaluation favors
the model trained with ObjAlive across all three criteria.
Table~\ref{tab:appendix-ablation-human-eval} (a) reports the full
response distribution, including preferences for the model
without ObjAlive and no-clear-difference responses.

\begin{table}[t]
  \centering
  \small
  \setlength{\tabcolsep}{8pt}
  \caption{\textbf{Full human evaluation results for the ablations.}
  Each ablation uses 10 held-out videos.
  Values are percentages of responses preferring either variant
  or reporting no clear difference, evaluated separately for
  interaction fidelity, visual quality, and camera control.}
  \label{tab:appendix-ablation-human-eval}
  \begin{tabular}{@{}lccc@{}}
    \toprule
    Response
    & \shortstack{Interaction\\fidelity}
    & \shortstack{Visual\\quality}
    & \shortstack{Camera\\control} \\
    \midrule
    \multicolumn{4}{@{}l}{
      \textit{(a) ObjAlive ablation on HOI videos}} \\
    \midrule
    w/ ObjAlive
      & \textbf{69.0} & \textbf{72.4} & \textbf{57.1} \\
    w/o ObjAlive
      & 15.2 & 11.4 & 17.1 \\
    No clear difference
      & 15.8 & 16.2 & 25.8 \\
    \midrule
    \multicolumn{4}{@{}l}{
      \textit{(b) Robotic fine-tuning ablation on robotic videos}} \\
    \midrule
    w/ robotic fine-tuning
      & 14.3 & 14.8 & 9.5 \\
    w/o robotic fine-tuning
      & 11.4 & 13.3 & 9.5 \\
    No clear difference
      & \textbf{74.3} & \textbf{71.9} & \textbf{81.0} \\
    \bottomrule
  \end{tabular}
\end{table}

The metrics of Appendix~\ref{sec:appendix-quantitative} agree with the human study
(Table~\ref{tab:objalive-metrics}). Adding ObjAlive lowers MEt3R and hand
PA-MPJPE, while camera errors are nearly unchanged.

\begin{table}[tbp]
\centering
\small
\setlength{\tabcolsep}{5pt}
\caption{\textbf{ObjAlive ablation on the held-out human--object videos.}
Metrics and protocols follow Table~\ref{tab:automatic-metrics}.}
\label{tab:objalive-metrics}
\begin{tabular}{@{}lcccZ@{}}
\toprule
& \multicolumn{2}{c}{Consistency with the source} & \multicolumn{2}{c}{Camera accuracy} \\
\cmidrule(lr){2-3} \cmidrule(l){4-5}
Variant & MEt3R$\downarrow$ & Hand PA-MPJPE (mm)$\downarrow$
& Trans.\ err.\ $\downarrow$ & Rot.\ err.\ ($^\circ$)$\downarrow$ \\
\midrule
w/o ObjAlive & \tablesecond{0.183} & \tablesecond{7.491} & \tablesecond{0.133} & \tablesecond{3.211} \\
w/ ObjAlive  & \tablebest{0.168} & \tablebest{7.061} & \tablebest{0.127} & \tablebest{3.198} \\
\bottomrule
\end{tabular}
\end{table}

\subsection{Robotic Fine-Tuning}
\label{sec:appendix-robot-finetuning}

We further fine-tune \method{} for 400 steps using approximately
9K multi-view sequences and 19K single-view videos from
RH20T~\citep{fang2024rh20t}, together with 3K single-view
videos from DROID~\citep{khazatsky2024droid}.
The DROID fine-tuning split is disjoint from all evaluation
episodes.

\begin{figure}[tbp]
  \centering
  \includegraphics[width=\linewidth]
    {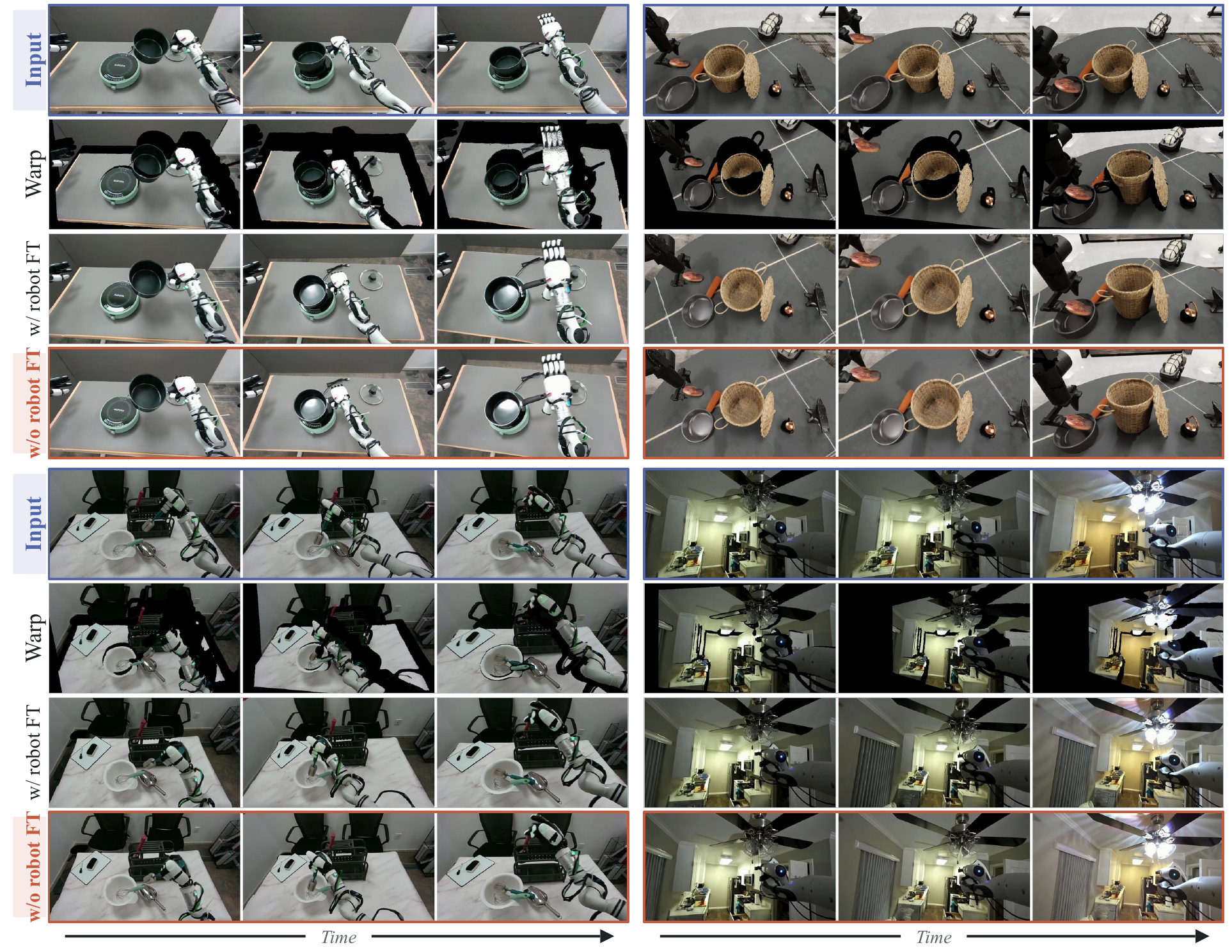}
  \caption{\textbf{Effect of additional robotic fine-tuning.}
  We compare \method{}, which uses no robot-specific fine-tuning,
  with a variant further fine-tuned on RH20T and DROID.
  Both variants use the same input videos and target camera
  trajectories, with frames shown at matched timestamps.}
  \label{fig:appendix-robot-finetuning}
\end{figure}

Table~\ref{tab:appendix-ablation-human-eval} (b) reports
human preferences on 10 held-out robotic videos.
Most responses indicate no clear difference across all three
criteria, with relatively few responses favoring either variant.
Figure~\ref{fig:appendix-robot-finetuning} complements these
results with qualitative comparisons under the same target
camera trajectories.

\subsection{Source and Warp Guidance}
\label{sec:appendix-cfg}
\begin{figure*}[tbp]
  \centering \includegraphics[width=\textwidth]{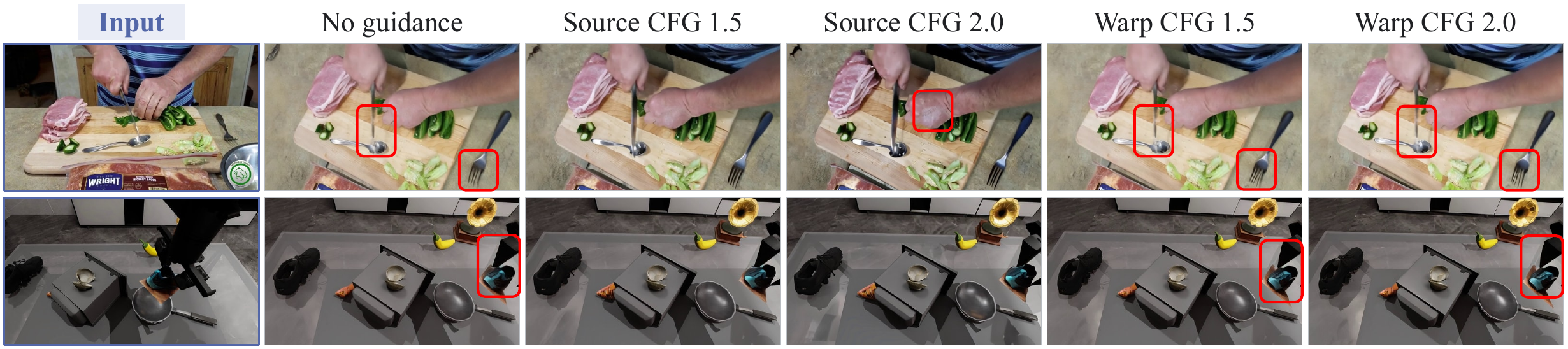}
  \caption{\textbf{Effect of source and warp classifier-free guidance.}
  Each row shows one example at a matched timestamp, with the target camera
  and random seed fixed across configurations. Red boxes highlight thin-structure artifacts, exaggerated hand
  texture, and disrupted gripper--object contact. Source CFG at $1.5$
  improves the highlighted details, while stronger source guidance
  introduces texture artifacts and warp guidance provides limited
  improvement.}
  \label{fig:appendix-cfg}
\end{figure*}

We examine classifier-free guidance (CFG)~\citep{ho2022classifier} applied
separately to the source-video and warp conditions in
Figure~\ref{fig:appendix-cfg}. Starting with both guidance scales set to $1$,
we increase one scale while keeping the other fixed. Without additional
guidance, thin structures such as the knife and fork are poorly resolved,
and the robot gripper appears disconnected from the manipulated object.
Source CFG at $1.5$ produces clearer thin structures and more plausible
gripper--object contact. Increasing the source scale to $2.0$, however,
introduces exaggerated texture on the human hands. Warp CFG at either
$1.5$ or $2.0$ leaves the thin-structure and contact artifacts 
unresolved. Overall, source CFG at $1.5$ offers the most balanced trade-off among fine-detail
preservation, interaction consistency, and natural appearance in these
qualitative comparisons.

\Needspace{8\baselineskip}
\subsection{Static Background Memory}
\label{sec:appendix-memory-ablation}
\begin{figure}[tbp]
  \centering
  \includegraphics[width=\textwidth]{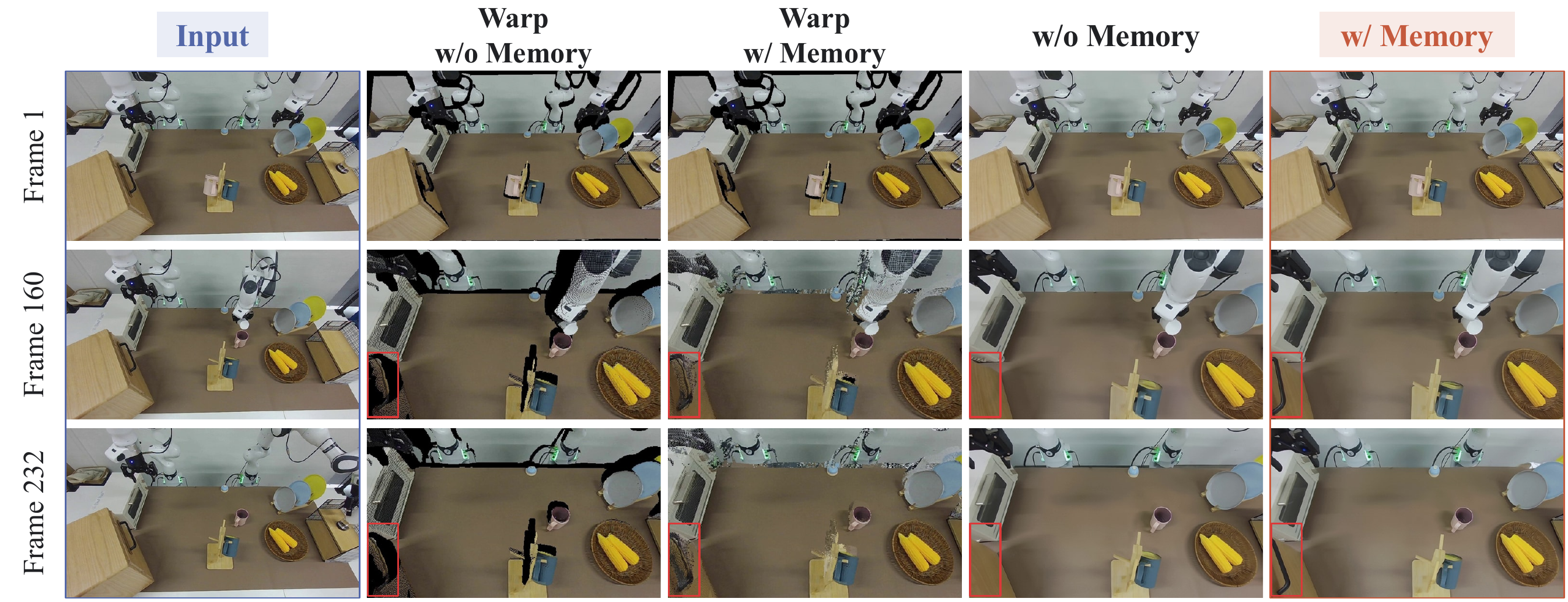}
  \caption{\textbf{Effect of 3D background memory.}
  Columns show the input, warps without and with memory, and
  the corresponding generated results. Rows show frames 1, 160,
  and 232 of the \textit{pouring water}~\citep{wu2024robomind} sequence.
  Red boxes highlight the drawer-handle region. Without memory,
  the generated handle disappears at the two later timestamps;
  with memory, it is preserved.}
  \label{fig:appendix-memory}
\end{figure}

Figure~\ref{fig:appendix-memory} compares long-video generation
with and without 3D background memory.
In the \textit{pouring water}~\citep{wu2024robomind} sequence, both variants initially
generate the drawer handle. Without memory, the handle disappears
at frames 160 and 232 as the viewpoint changes. With memory,
previously generated background observations supplement the warps,
and the handle remains visible at both timestamps.
This example illustrates how reusing background content helps
preserve scene details across generation windows.

\section{Additional Qualitative Results}
\label{sec:appendix-qualitative}

\subsection{More Results on Human--Object Interactions}
\label{sec:appendix-hoi}
\label{sec:appendix-hoi-comparisons}
\paragraph{Qualitative comparisons.}

\begin{figure}[tbp]
  \centering
  \includegraphics[width=\textwidth]{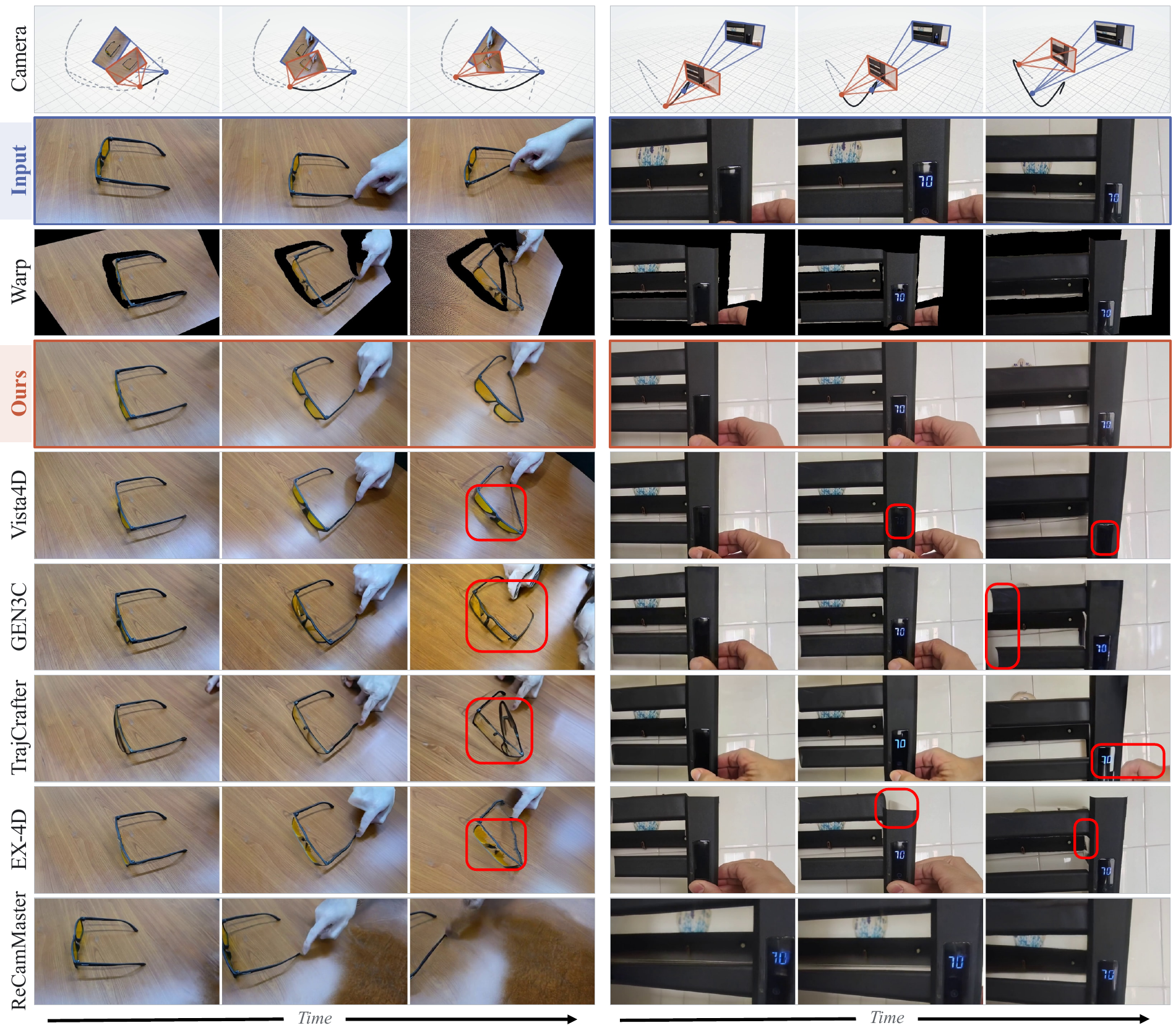}
  \caption{\textbf{Additional qualitative comparisons on human--object
interaction videos.} In \textit{folding eyeglasses}~\citep{song2024reacto}, our method better
preserves the thin frame, hinged temples, and fingertip contact under large viewpoint changes. In \textit{activating a heated towel rack}~\citep{cheng2025switch}, it
maintains the hand, control panel, and illuminated display more consistently
than competing methods. Blue and orange denote the input and target cameras,
while the black curve marks the traversed camera path.}
  \label{fig:appendix-hoi-glasses-heat}
\end{figure}

\begin{figure}[tbp]
  \centering
  \includegraphics[width=\textwidth]{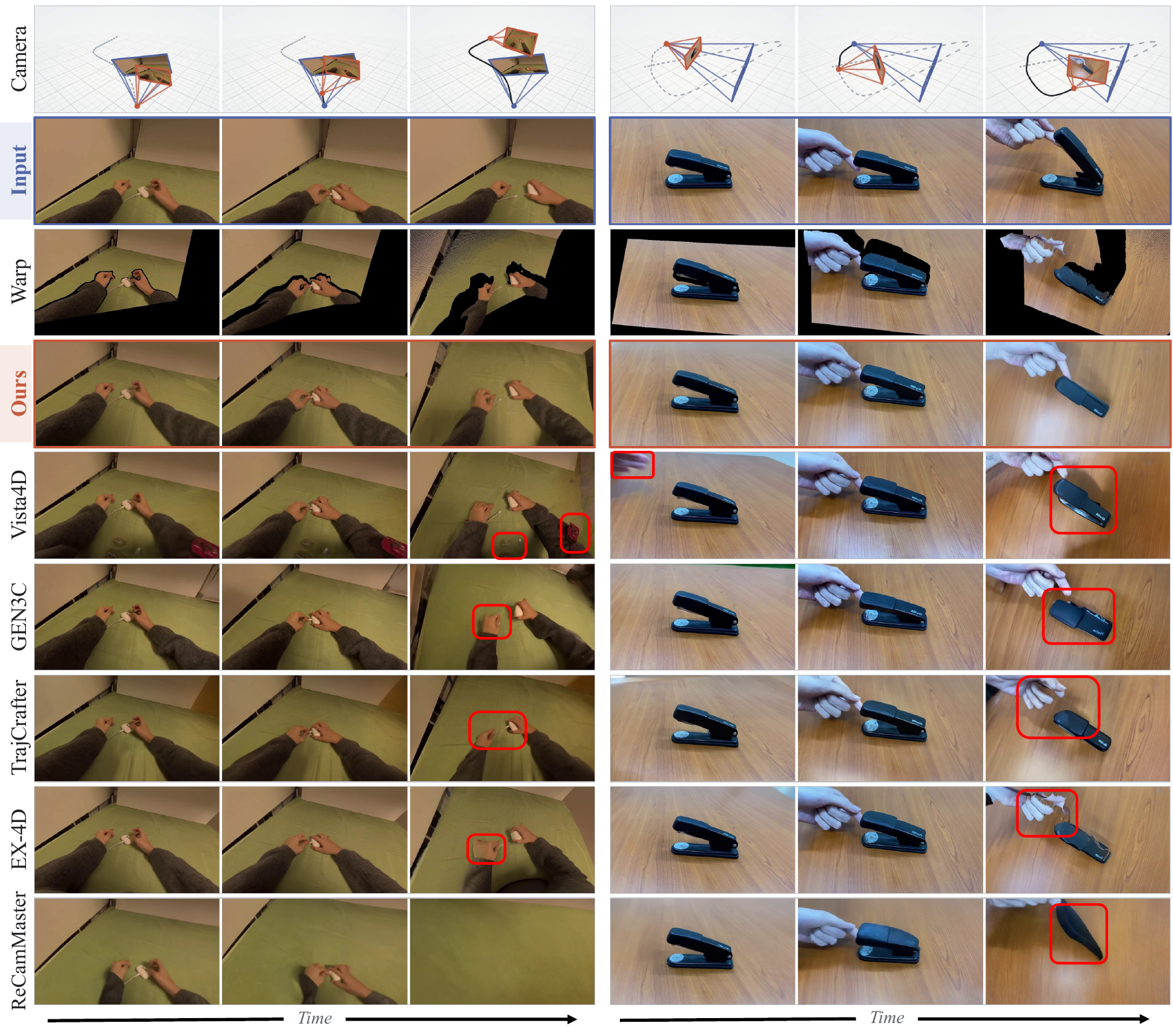}
  \caption{\textbf{Additional qualitative comparisons on human--object
interaction videos.} In the \textit{unplugging an AirPods case}~\citep{hoque2026egodex} sequence, competing methods introduce artifacts or implausible content in newly revealed regions. Our method completes these regions more coherently while
preserving the unplugging action. In the \textit{opening a stapler}~\citep{song2024reacto} sequence, it maintains the articulated structure and
its interaction with the hand, while competing methods often deform or
disconnect object parts.}
  \label{fig:appendix-hoi-airpods-stapler}
\end{figure}

Figures~\ref{fig:appendix-hoi-glasses-heat}
and~\ref{fig:appendix-hoi-airpods-stapler} present additional comparisons on
held-out human--object interaction videos. These sequences evaluate the model's ability to handle thin articulated structures, small contact regions, and visually subtle appearance changes associated with object-state transitions, such as the illuminated display on the heated towel rack. In
\textit{folding eyeglasses} and \textit{opening a stapler}, competing methods
often distort thin object parts or produce implausible articulations. In the \textit{unplugging an AirPods case} sequence, competing methods introduce artifacts or implausible content in newly revealed regions. Our method completes these regions more coherently while
preserving the unplugging action. The \textit{heated towel rack} sequence further
tests whether the control panel and illuminated display remain consistent as
the viewpoint changes. Our method more reliably preserves the object structure
and interaction state across these examples.

\paragraph{More results from our method.}
\label{sec:more-ours}

\begin{figure}[tbp]
  \centering
  \includegraphics[width=\textwidth]{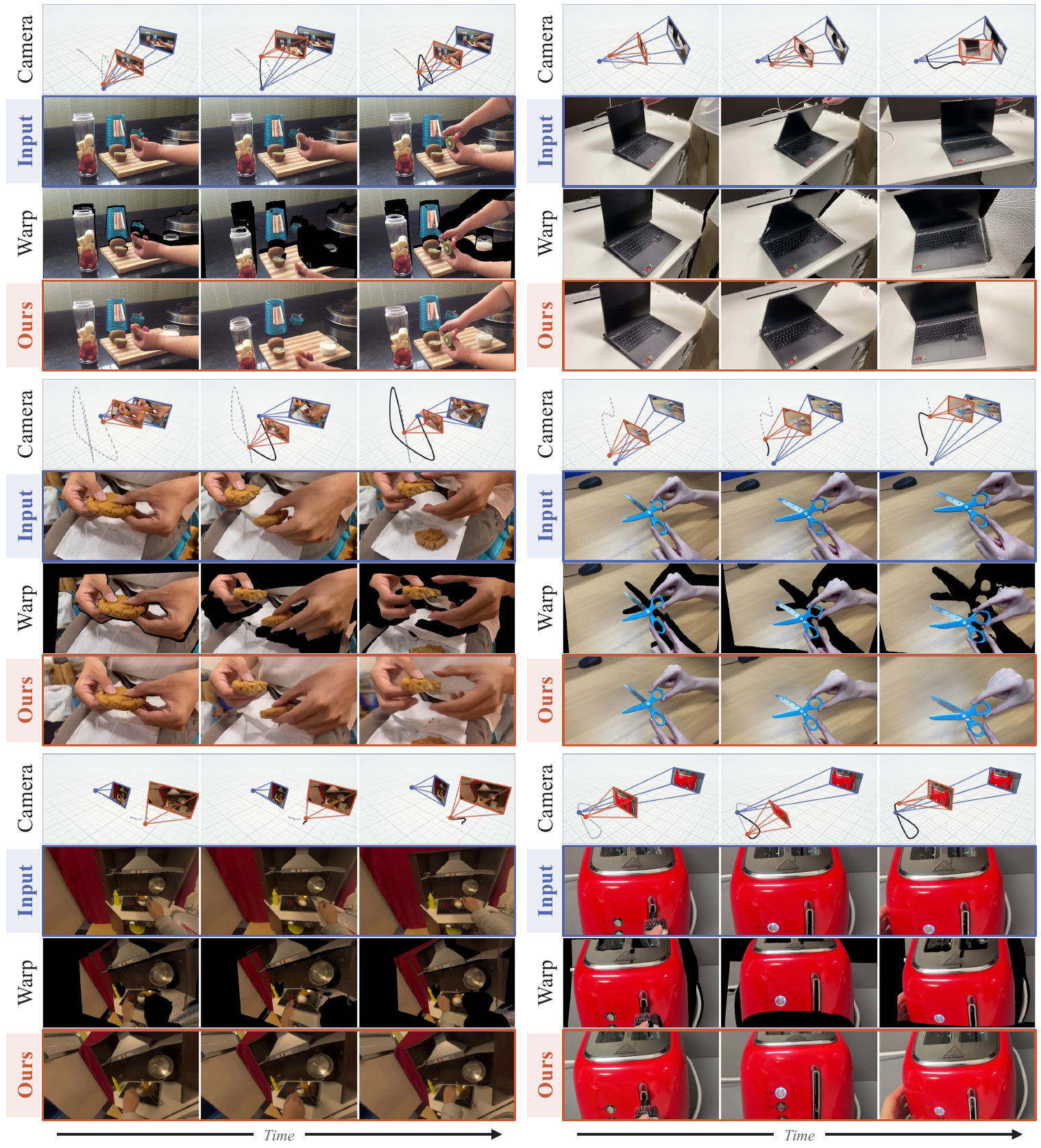}
  \caption{\textbf{Additional results from our method on diverse human--object
interactions.} From top to bottom, the examples show \textit{peeling a kiwi}~\citep{mandikal2025spoc}
and \textit{adjusting a laptop screen}~\citep{song2024reacto}; \textit{breaking a cookie}~\citep{chen2024m3vos_2025_CVPR} and
\textit{opening and closing scissors}~\citep{song2024reacto}; and \textit{frying an egg}~\citep{hoque2026egodex} and
\textit{lowering a toaster lever}~\citep{cheng2025switch}. These examples cover non-rigid deformation,
topology changes, articulated motion, and changes in appearance and object
state.}
  \label{fig:appendix-hoi-showcase}
\end{figure}

Figure~\ref{fig:appendix-hoi-showcase} presents further results from our method
across diverse human--object interactions. Peeling a kiwi and breaking a cookie involve non-rigid deformation and topology changes, while the laptop and scissors sequences require consistent articulated motion. The toaster sequence tests whether the model preserves a subtle state-dependent appearance change as the lever is lowered and the indicator light turns on. Together with frying an egg, these examples broaden the range of interactions covered by our evaluation.

\subsection{More Results on Robotic Manipulation}
\label{sec:appendix-robotics}

\paragraph{Additional evaluation videos.}
We also evaluate on full-body robot manipulation videos
from prior work~\citep{li2025clone,lin2026humanoidmimicgen,luo2026sonic,zhong2025humanoidexo}. These videos complement
the evaluation datasets described in the main paper by extending
the evaluation to full-body robot embodiments.

\begin{figure}[tbp]
  \centering
  \includegraphics[width=\textwidth]{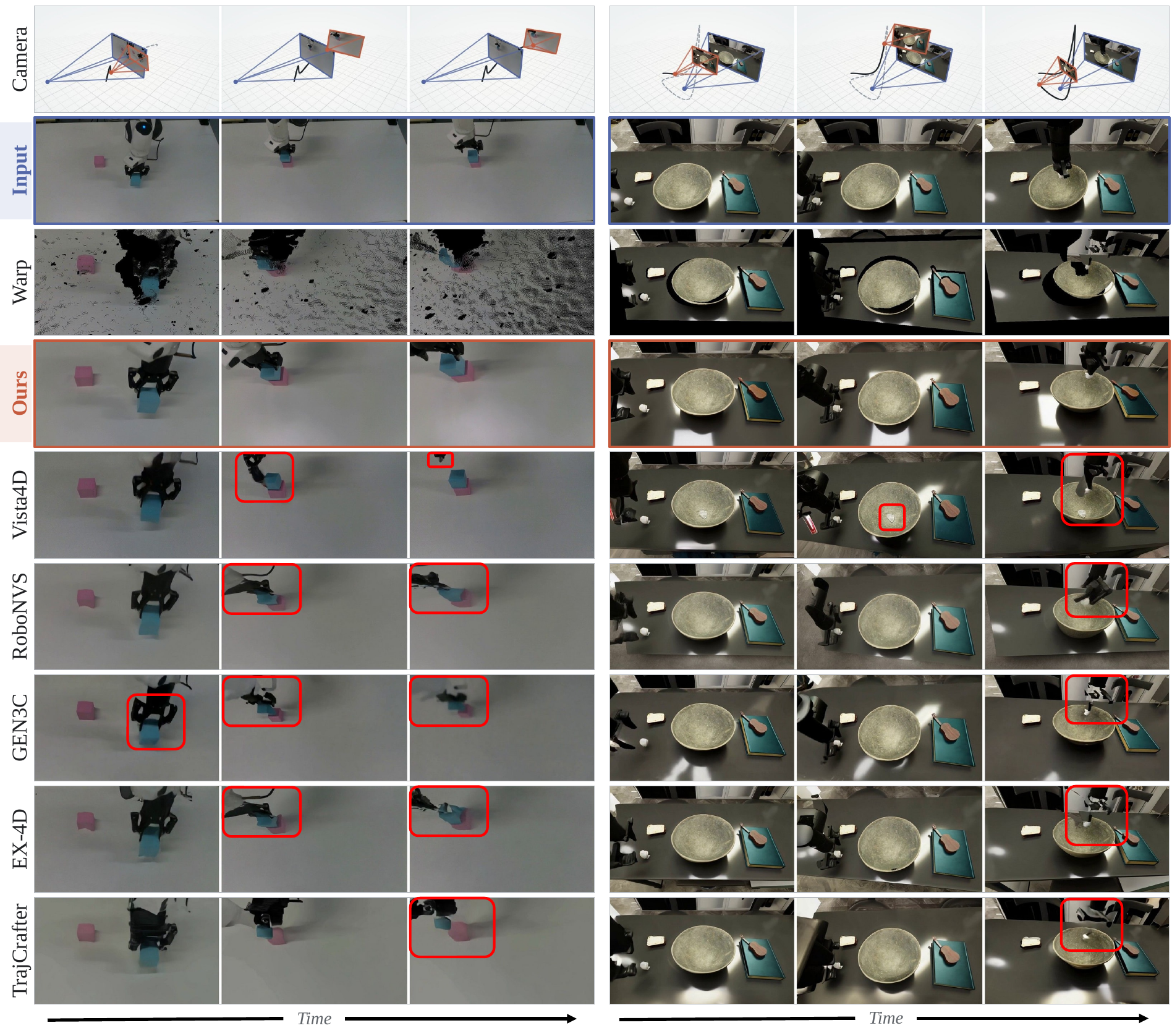}
  \caption{\textbf{Additional qualitative comparisons on robotic
  manipulation videos.}
  In \textit{block stacking}~\citep{wu2024robomind}, competing methods
  produce malformed grippers, blurred or deformed blocks, or incorrect
  spatial relationships between the blocks. Our method better preserves
  gripper geometry and the relative positions of the blocks during stacking.
  In \textit{placing an object in a bowl}~\citep{zhao2026synthverse},
  competing methods produce distorted or fragmented robot arms,
  while our method better preserves the arm structure throughout
  the manipulation.}
  \label{fig:appendix-robotics-bin-cup}
\end{figure}

\begin{figure}[tbp]
  \centering
  \includegraphics[width=\textwidth]{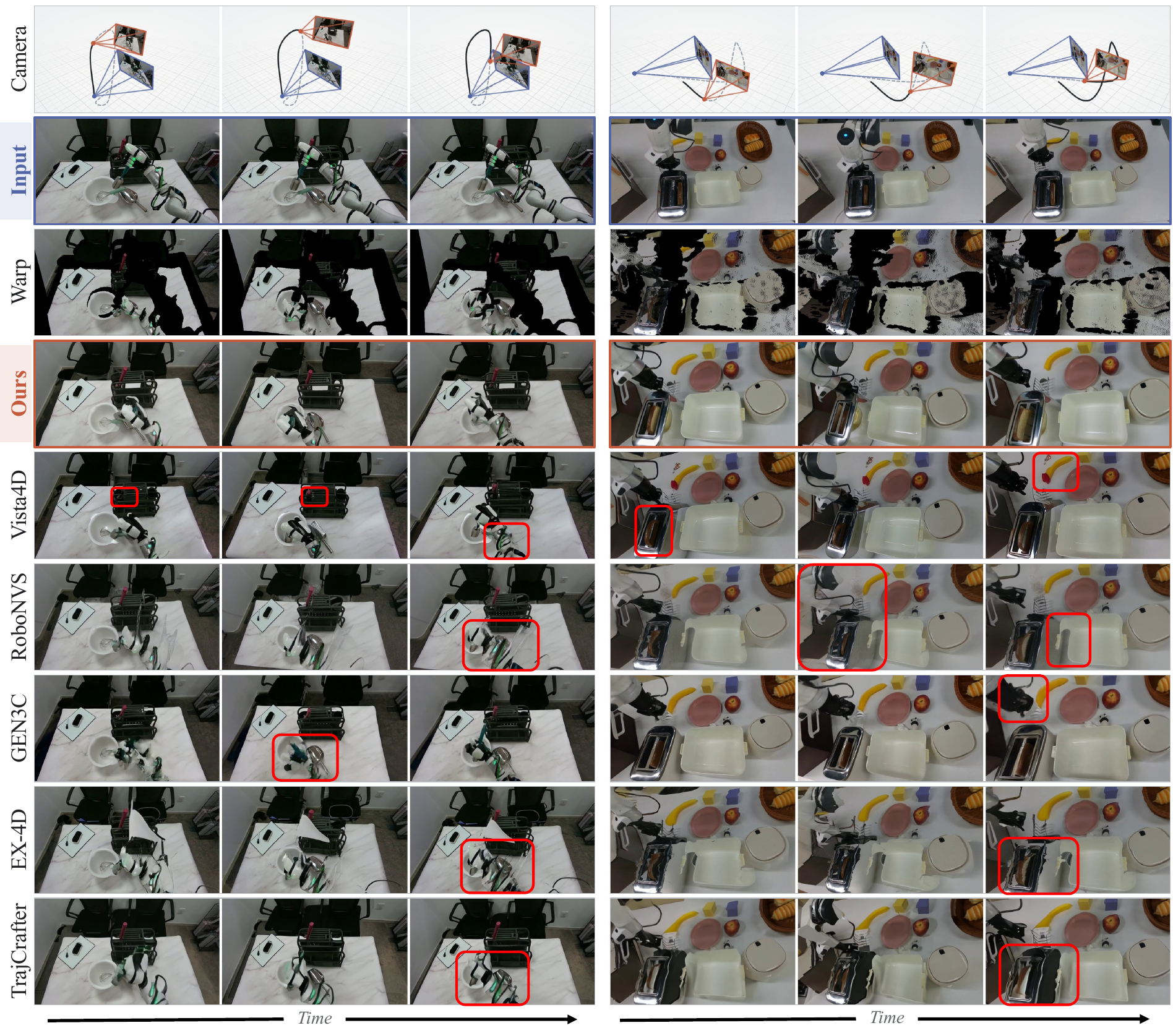}
  \caption{\textbf{Additional qualitative comparisons on robotic
  manipulation videos.}
  In \textit{placing a brush in a bowl}~\citep{li2025vitra} and
  \textit{turning a knob}~\citep{wu2024robomind}, competing methods produce
  distorted grippers, fragmented object boundaries, or artifacts
  around the interaction region. Our method better preserves
  the robot and object structure under the requested camera motion.}
  \label{fig:appendix-robotics-brush-knob}
\end{figure}

\paragraph{Qualitative comparisons.}
Figures~\ref{fig:appendix-robotics-bin-cup}
and~\ref{fig:appendix-robotics-brush-knob} present additional
comparisons on held-out robotic manipulation videos.
Alongside Vista4D~\citep{lin2026vista4d},
RoboNVS~\citep{cai2026beyond}, and GEN3C~\citep{ren2025gen3c},
we include EX-4D~\citep{hu2025ex} and
TrajectoryCrafter~\citep{yu2025trajectorycrafter}.
These examples involve gripper--object contact, thin object parts,
and substantial occlusions from robot arms.
Competing methods can distort the manipulated objects, fragment
gripper geometry, or alter the spatial relationship between the
gripper and object. These errors are particularly visible around
the gripper and blocks in the stacking sequence, the held brush,
and the gripper operating the knob.
Our method better preserves these local structures and contact
relationships while completing newly visible regions.

\begin{figure}[tbp]
  \centering
  \includegraphics[width=\textwidth]{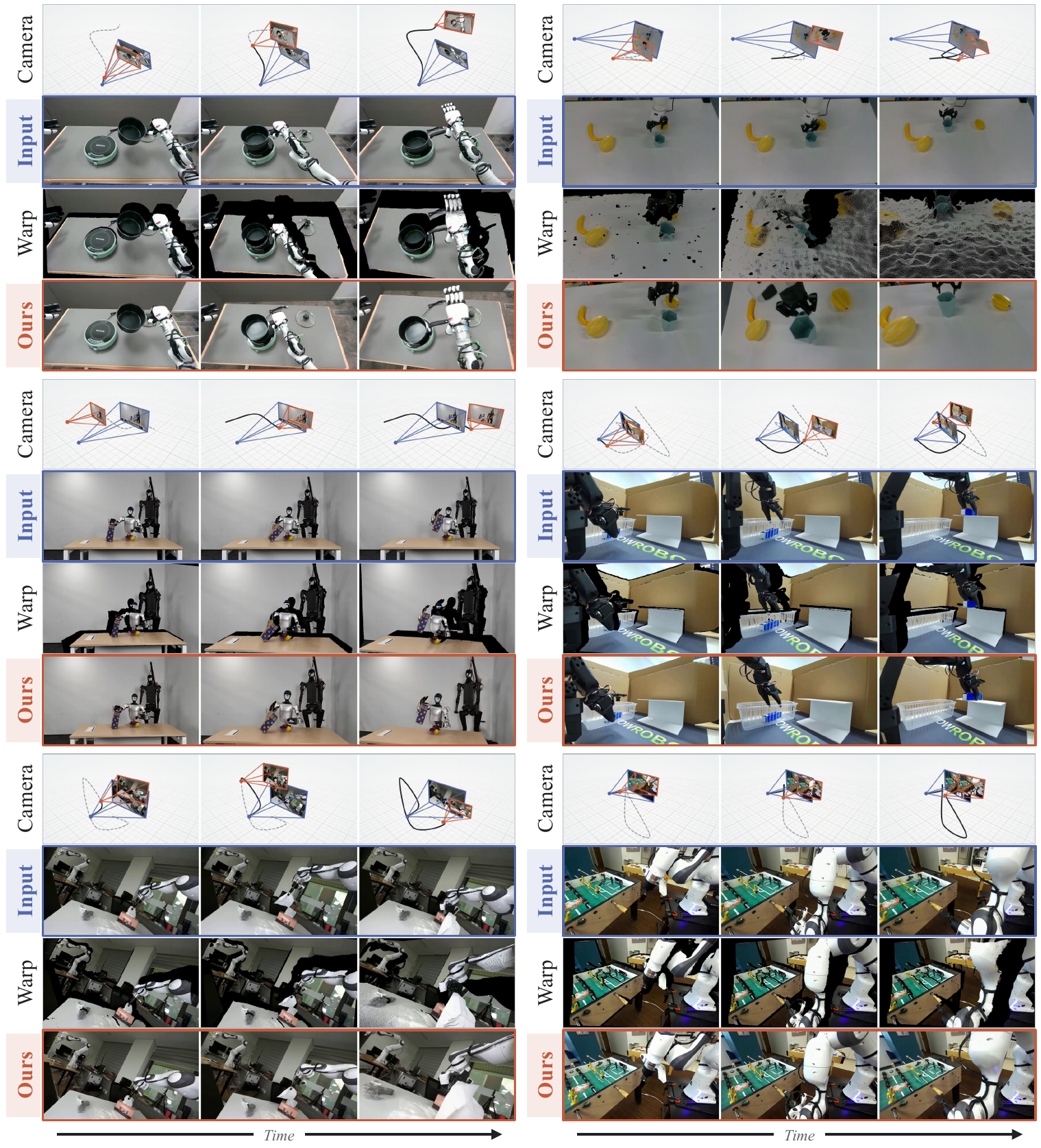}
  \caption{\textbf{Additional results from our method on diverse
  robotic manipulation videos.}
  From top to bottom, the examples show
  \textit{placing a pot on a cooker}~\citep{li2025vitra} and \textit{moving a cup}~\citep{wu2024robomind};
  \textit{lifting a box}~\citep{li2025clone} and \textit{manipulating an eye-drop bottle}~\citep{selvaraj2026armnetbench};
  and \textit{pulling a tissue}~\citep{khazatsky2024droid} and \textit{twisting a foosball handle}~\citep{khazatsky2024droid}.
  Our results preserve grasp relationships, robot and object
  structure, and tissue deformation while completing regions
  missing from the geometric warps.}
  \label{fig:appendix-robotics-showcase}
\end{figure}

\paragraph{More results from our method.}
Figure~\ref{fig:appendix-robotics-showcase} presents further results
across different robot embodiments and manipulation tasks.
The pot, cup, eye-drop bottle, and twisting sequences involve
maintaining grasp or contact as the camera moves around the
interaction. Lifting a box extends the evaluation to a humanoid
robot manipulating an object, while pulling a tissue
introduces non-rigid deformation.
In these examples, our method completes regions missing from the
geometric warps while preserving robot and object structure,
contact relationships, and interaction dynamics.

\subsection{Long-Video Camera Control}
\label{sec:appendix-long-video-results}

\begin{figure}[tbp]
  \centering
  \includegraphics[width=\textwidth]{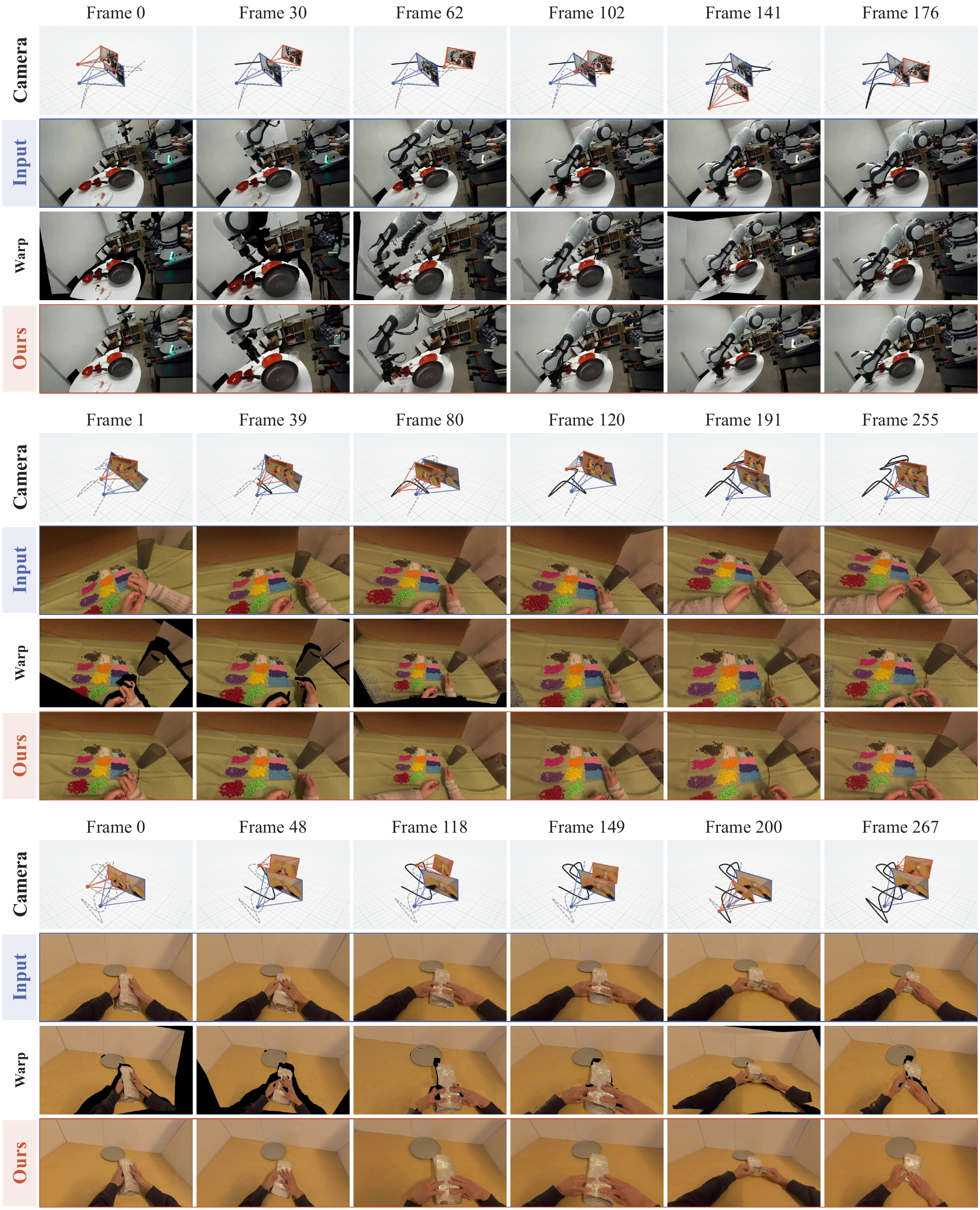}
  \caption{\textbf{Additional results on long-video camera control.}
  From top to bottom, the examples show \textit{wiping a table}~\citep{khazatsky2024droid},
  \textit{threading beads}~\citep{hoque2026egodex}, and \textit{wrapping food in foil}~\citep{hoque2026egodex}.
  Each group includes camera diagrams, input frames, warps, and
  our results at six labeled frame indices. Our results preserve interaction
  structure while completing missing content across multiple
  generation windows.}
  \label{fig:appendix-long-video-results}
\end{figure}

Figure~\ref{fig:appendix-long-video-results} presents additional
long-video results spanning multiple generation windows.
In \textit{wiping a table}~\citep{khazatsky2024droid}, \method{} maintains the robot structure
and tabletop layout as the gripper moves across the surface.
The \textit{threading beads}~\citep{hoque2026egodex} sequence involves small objects and
fine hand movements, while \textit{wrapping food in foil}~\citep{hoque2026egodex} introduces
deformation of thin, reflective material. In these examples,
our method completes regions missing from the warps while retaining
the interaction structure and surrounding scene under the changing
viewpoint.

\subsection{Additional 4D Reconstruction Examples}
\label{sec:appendix-reconstruction}

\paragraph{Reconstruction setup.}
We use frozen, released Pi3X~\citep{wang2025pi} and
OmniX~\citep{jiang2026omnix} checkpoints without fine-tuning.
We uniformly sample 16 frames from each input video and select the
same frame indices from its generated counterpart, assuming that
the actions remain synchronized.
Both streams undergo aspect-preserving resizing and center cropping
to $504\!\times\!280$ pixels.
For each model, we run inference twice: once on the 16 input frames,
and once on those frames followed by the 16 generated frames.
Each run processes all sampled frames jointly; OmniX additionally
receives video and frame indices.
No camera poses, intrinsics, or depths are supplied, including the
camera trajectories used for generation.

\paragraph{Comparison visualization.}
We align the joint reconstruction to the input-only result with one
robust, sequence-wide similarity transform fitted to confidence-screened
corresponding source pixels across all 16 timesteps.
The transform is fixed across time and uses no ground-truth calibration.
We render predicted pointmaps using the same 50,000 source-pixel indices
and colors in both conditions at every timestep, under a shared
inspection camera and crop.
Generated-view points are hidden, and displayed points undergo no
confidence pruning, static merging, or temporal accumulation.
This comparison isolates changes in estimated source-view geometry.

\begin{figure}[t]
  \centering
  \setlength{\abovecaptionskip}{4pt}
  \includegraphics[width=\linewidth]{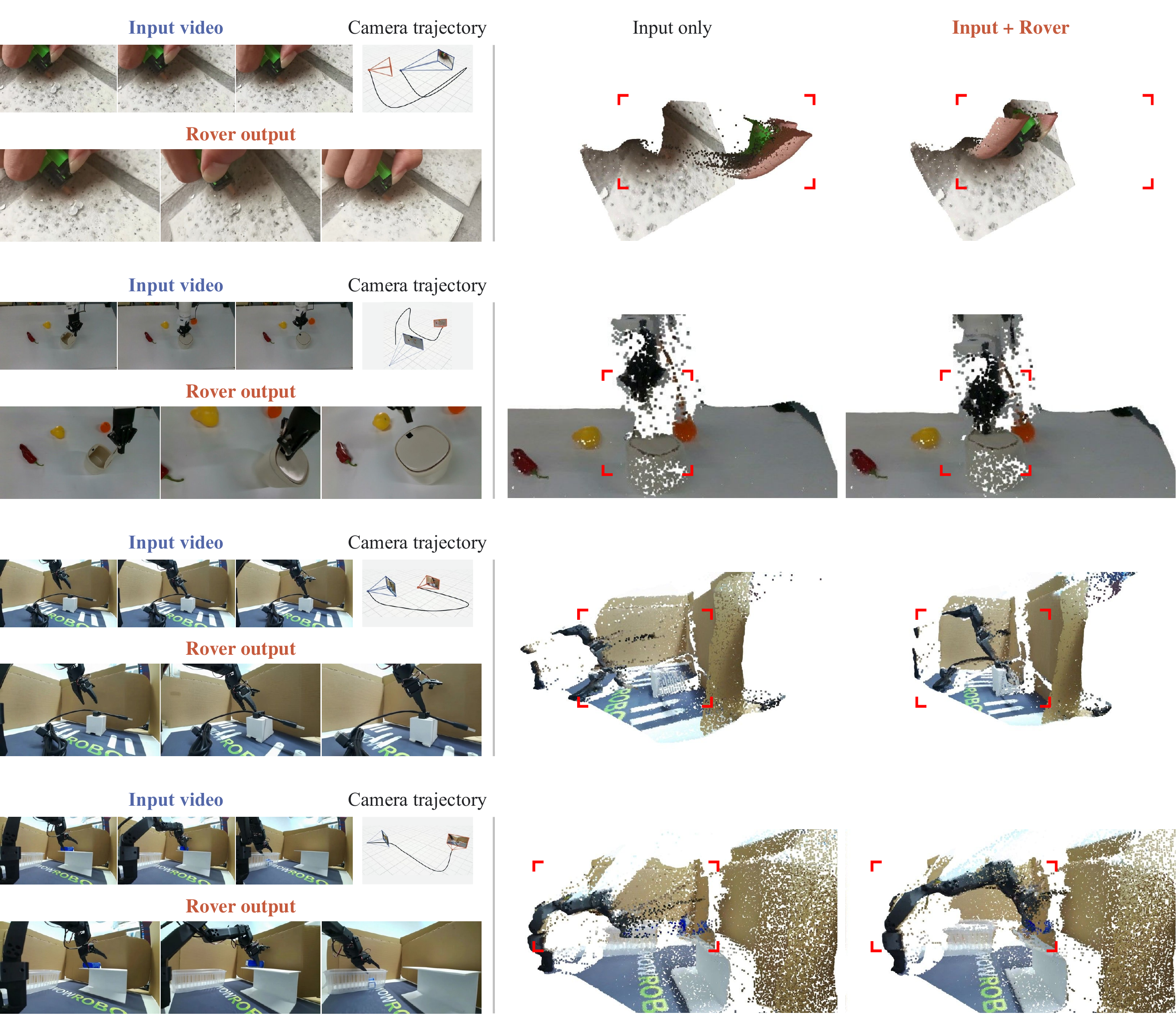}
  \caption{\textbf{Additional qualitative 4D reconstruction examples.}
  Input and generated keyframes accompany target camera trajectories
  (blue: source; orange: target). Pointmaps at the middle keyframe compare
  input-only and joint reconstruction using Pi3X (top two rows) and OmniX
  (bottom two). Each pair retains only source-view points under the same
  inspection camera and crop, with static merging off.
  Corners mark corresponding regions.}
  \label{fig:reconstruction-additional}
\end{figure}

\paragraph{Additional examples.}
Figure~\ref{fig:reconstruction-additional} extends the qualitative study in
Section~\ref{sec:exp-reconstruction} to four additional interactions.
We use Pi3X for the first two rows and
OmniX for the last two, keeping the reconstruction
model fixed within each comparison.
With the generated view, the hand and lighter are less stretched, the
visible gripper--lid gap is smaller, and the robot arms appear less
flattened toward the workspace. Surfaces remain incomplete.

\paragraph{Contact in the reconstructions.}
To quantify the examples in Figure~\ref{fig:reconstruction-application} and
Figure~\ref{fig:reconstruction-additional}, we measure how close the hand or gripper is to
the object it touches. In the frames where the two touch in the image, according to
SAM3~\citep{carion2025sam3segmentconcepts} masks, we measure the 3D gap between them in the
reconstructed source view, taken as the mean of the 10 smallest distances from hand or gripper points to object points, and divide it by the distance of the hand or gripper from the
camera. In true contact, this gap should be close to zero. We use the reconstruction model
shown in each figure and average over the contact frames of each example. Adding the
\method{} view reduces the gap in all four examples (Table~\ref{tab:contact-gap}). The
cable-holder example is left out because the gripper does not stay in contact with an
object there.
 
\begin{table}[tbp]
\centering
\small
\setlength{\tabcolsep}{6pt}
\caption{\textbf{Contact gap in the 4D reconstruction examples.}
Gap between the hand or gripper and the object it touches, as a percentage of the
hand's or gripper's distance from the camera (lower is better), reconstructed from the
source video alone $\rightarrow$ with the added \method{} view.}
\label{tab:contact-gap}
\begin{tabular}{@{}cccc@{}}
\toprule
Hand--lever & Hand--lighter & Gripper--lid & Gripper--box \\
\midrule
27.9 $\rightarrow$ \textbf{9.4} & 4.0 $\rightarrow$ \textbf{3.5} & 7.5 $\rightarrow$ \textbf{3.1} & 46.8 $\rightarrow$ \textbf{24.2} \\
\bottomrule
\end{tabular}
\end{table}

\section{Limitations and Future Work}
\label{sec:appendix-discussion}

\paragraph{Limitations.}
\method{} improves interaction fidelity and visual quality
under object-centric viewpoint changes.
It also generalizes to robotic manipulation without
robot-specific fine-tuning.
However, several limitations remain.
The coverage and realism of ObjAlive depend on the
input images, event prompts, and underlying video generator;
artifacts and implausible dynamics may remain despite filtering.
For long videos, errors can accumulate through history
conditioning, while inaccurate dynamic-object masks can
introduce moving content into the static background memory.
Inference remains time-consuming due to multi-step diffusion
sampling and geometry processing, limiting interactive use.
Finally, visual quality and human preference do not establish
physical correctness or downstream robot-policy utility.

\begin{figure}[tbp]
  \centering
  \includegraphics[width=\linewidth]
    {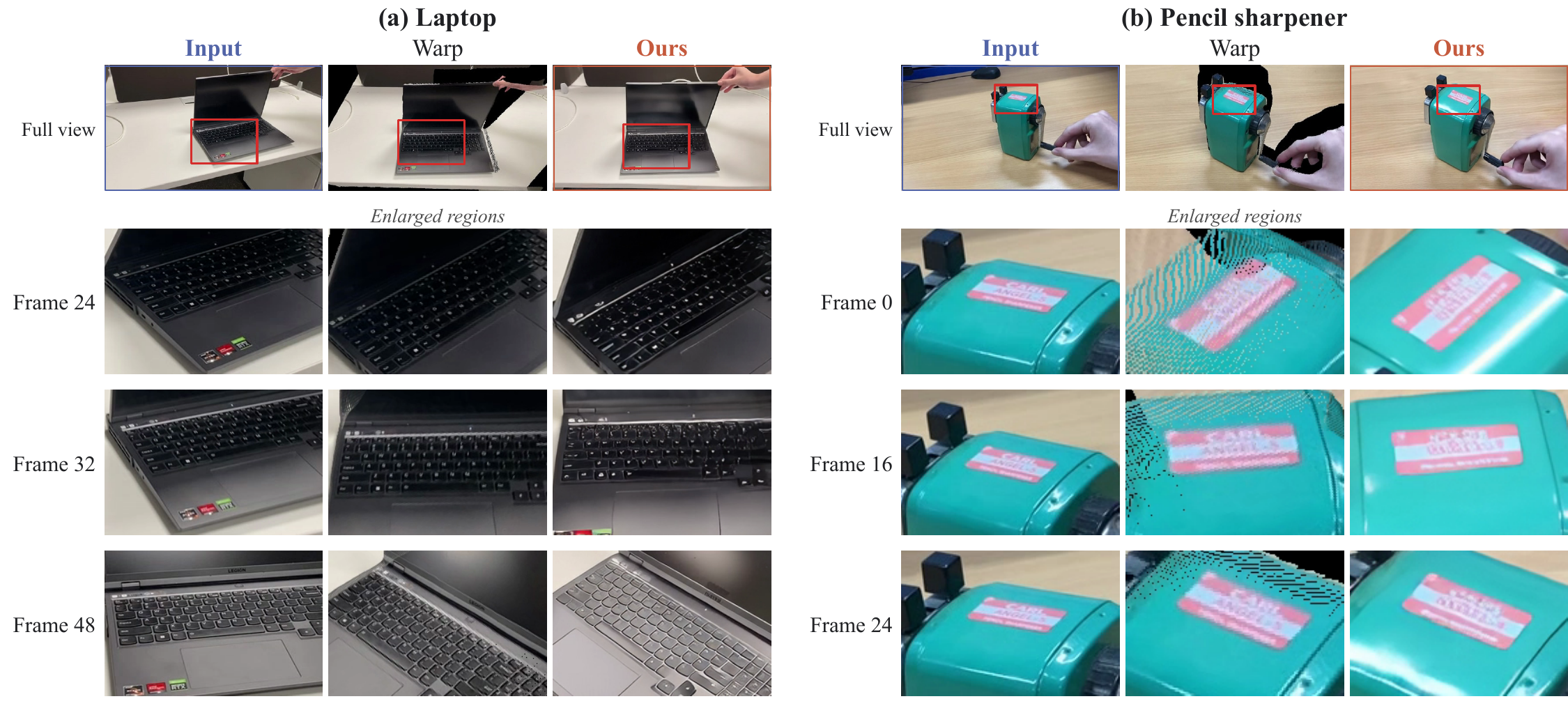}
  \caption{\textbf{Failure cases in preserving fine visual details.}
  Input frames, geometric warps, and generated views are shown
  for a laptop and a pencil sharpener.
  Enlarged regions reveal distorted keyboard details and
  inconsistent label text across frames.
  Red boxes indicate the enlarged regions.}
  \label{fig:appendix-failure-cases}
\end{figure}

\paragraph{Failure cases.}
Figure~\ref{fig:appendix-failure-cases} illustrates limitations
in preserving fine visual details under viewpoint changes.
In the laptop sequence, \method{} does not consistently
preserve the keyboard structure and key markings.
In the pencil-sharpener sequence, the printed label is
distorted and its characters vary across frames.
These examples show that plausible overall appearance does
not guarantee faithful reproduction of small text and
repetitive structures.

\paragraph{Future work.}
Future directions include broadening object--event coverage
and improving quality control for generated training videos.
More robust history conditioning and more reliable separation
of static and dynamic content could improve long-video consistency.
Faster sampling and more efficient geometry processing could
make reshooting more practical for interactive applications.
Contact-aware evaluation and downstream robotic tasks would
further assess physical consistency and task utility beyond
visual quality and human preference.

\end{document}